\documentclass[10pt,twocolumn,letterpaper]{article}

\usepackage[margin=0.75in, columnsep=0.25in]{geometry}
\usepackage{times}
\usepackage{microtype}

\usepackage{graphicx}
\usepackage{amsmath,amssymb}
\usepackage{booktabs}
\usepackage[numbers,sort&compress]{natbib}
\usepackage{xspace}
\usepackage[font=small,labelfont=bf]{caption}

\makeatletter
\DeclareRobustCommand\onedot{\futurelet\@let@token\@onedot}
\def\@onedot{\ifx\@let@token.\else.\null\fi\xspace}

\makeatother

\usepackage{makecell}
\usepackage{amsthm}
\newtheorem{definition}{Definition}[section]
\usepackage{algorithm}
\usepackage{algorithmic}
\usepackage{multirow}
\usepackage[table]{xcolor}

\newtheorem{proposition}{Proposition}

\definecolor{linkblue}{rgb}{0.21,0.49,0.74}
\usepackage[pagebackref,breaklinks,colorlinks,allcolors=linkblue]{hyperref}
\usepackage[capitalize]{cleveref}

\title{Scalable Topological Clustering through the Lens\\ of Persistent Distributions}

\author{
Kaifeng Zhang\\
State Key Laboratory for Novel\\
Software Technology \& \\School of
Artificial Intelligence\\
Nanjing University\\
{\tt\small zhangkf2022@lamda.nju.edu.cn}
\and
Kai Ming Ting\\
State Key Laboratory for Novel \\
Software Technology \& \\School of
Artificial Intelligence\\
Nanjing University\\
{\tt\small tingkm@nju.edu.cn}
}

\begin{document}
\maketitle

\begin{abstract}

Topological clustering partitions a point cloud into distinct sets, each corresponding to a topological structure like a loop or high-dimensional void. This requires point representations to encode the multiscale structures found by persistent homology (PH). Existing methods rely on post-PH Hodge Laplacian computations, introducing high time complexity due to massive simplex spaces and high structural complexity of point cloud.
 To overcome this computational bottleneck, we propose Persistent Cycle Support Representation (PCSR), a simple and scalable framework that reformulates topological clustering through a distributional perspective. Instead of relying on computationally heavy Hodge Laplacian operators in simplex space, PCSR reuses the representative cycles naturally produced during PH reduction and models them as persistent distributions over their supporting vertices. By leveraging a shared distributional kernel, PCSR computes all point-to-structure responses in the input space via a straightforward matrix multiplication and yields expressive point representations.  Evaluations show that PCSR achieves comparable clustering performance to existing methods while offering improvements in post-PH runtime and memory usage.
\end{abstract}

\section{Introduction}

\label{sec:introduction}


Topological clustering \cite{tpcc,grande2025pointlevel} aims to partition a point cloud according to the topological structures formed by its samples such that points in one cluster share a common structure like a loop or higher-dimensional void. Unlike conventional clustering \citep{ester1996density,ng2001spectral}, which primarily
relies on pairwise proximity or local neighborhoods, topological clustering
requires a point-level characterization of global topology---a
representation that connects individual points with their associated topological structures.

Topological Data Analysis \cite{edelsbrunner2000topological} provides tools for describing topological structure.
Persistent homology (PH) \cite{wasserman2018topological} tracks topological structures like connected components, loops, and voids (cycles in dimensions 0, 1, and 2, respectively) across a
filtration of simplicial complexes built from the point cloud. As the scale parameter grows, individual topological structures emerge and then disappear at different scales. PH records each `survival'
event of a topological structure as interval $[b,d)$, where $b$ and $d$ are the birth and death scales.
The collection of intervals forms a Persistence Diagram (PD), in which each interval is referred as a topological feature in a given homology dimension.


While a PD provides a multiscale topological summary of the point cloud \citep{PDstable1,PDstable2}, it only records the existence of topological structures, not their relations to individual points. This leaves a gap between structure-level summaries and the point-level representations required for topological clustering.

\begin{figure*}
    \centering
\includegraphics[width=\linewidth]{
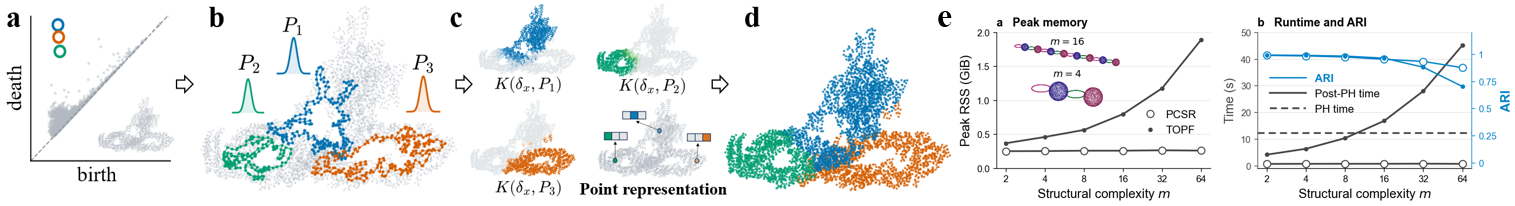
    }
    \caption{Workflow of PCSR on the NALCN membrane protein channelosome (a--d) \citep{kschonsak2022structural}: (a) compute persistence diagram of the input point cloud and select persistent topological features (blue, brown and green); (b) extract corresponding representative cycles and  build persistent distributions in input space $\mathbb{R}^3$; (c) build PCSR via distributional point-to-distribution similarity; (d) $k$-means clustering result on PCSR. And (e) scaling structural complexity $m$ with fixed number of points $n=12800$. PCSR and TOPF both use alpha complex and have nearly identical PH runtime. The dashed line marks the mean PH runtime (12.22s), with maximum absolute deviations of 0.73s.}
    \label{fig:protein-demo}
\end{figure*}
Recent methods \cite{tpcc,grande2025pointlevel} bridge this gap by pairing PH with representation construction via Hodge theory \cite{lim2020hodge,schaub2020random}. TPCC \citep{tpcc} use eigendecomposition to compute harmonic spaces at a scale guided by PH, while TOPF \citep{grande2025pointlevel} projects representative cycles into these spaces to aggregate simplex weights. Although these methods map global topology to point representations, computing the post-PH Hodge Laplacian introduces a scalability bottleneck due to the following factors: (1) \textbf{dependency on simplex space:} Hodge Laplacian requires an $N_q \times N_q$ matrix operating on the space of $q$-simplices. Because simplices of higher dimensions $N_q$ outnumber vertices $n$ combinatorially ($N_q \gg n$) when $n$ is large, solving the resulting spectral (TPCC) or sparse linear (TOPF) systems restricts their application to small point clouds; (2) \textbf{dependency on structural complexity:} Structural complexity $m$ is the number of topological structures in point cloud. Extracting $m$ distinct structures requires independently solving $m$ separate Hodge systems in TOPF \cite{grande2025pointlevel}. Given the high cost of solving even a single $N_q \times N_q$ simplex system, this $O(m)$ multiplier renders existing methods computationally intractable on datasets with numerous topological structures (Figure \ref{fig:protein-demo}e).

To bypass the computational bottleneck, we reformulate topological clustering through a distributional lens. Recent work \cite{ting2026achieve} demonstrates that representing clusters as probability distributions enables efficient comparisons between points and clusters via distributional kernel . Building on this concept, we introduce Persistent Cycle Support Representation (PCSR), a framework operating strictly in the input ambient space, which is combinatorially smaller than high-order simplex space.



Standard PH reduction extracts representative cycles for each topological structure (cycle). While their supporting vertices geometrically trace the structure, they form only a sparse skeleton of the full, dense structure. Instead of computing heavy Hodge Laplacians to smooth this sparse signal across the simplex space, PCSR models these vertices directly as a \emph{persistent distribution} in input space. By modeling every input point as a Dirac distribution, we evaluate its similarity to each persistent distribution via a distributional kernel \citep{smola2007hilbert,ting2020-IDK}. \emph{Intuitively, the distribution view enables kernel to diffuse the structural influence of the sparse cycles across the entire data manifold without simplex connections.} This operation produces a response matrix where rows correspond to input points and columns represent persistent topological structures. High values indicate that a point lies distributionally close to the geometric support of a specific topological structure. Because points sharing a topological structure exhibit similar response profiles, we can group them by applying standard clustering algorithms directly to this matrix. The workflow of PCSR is given in Figure \ref{fig:protein-demo}(a--d).

PCSR provides a direct route from global topology to point representations that  bypasses the computational bottleneck. First, it eliminates the dependency on 
simplex space. By extracting only the support vertices of representative cycles, PCSR restricts all subsequent operations to the smaller input space. Second, it renders the empirical dependency on structural complexity negligible by replacing linear solvers \cite{grande2025pointlevel} with a shared kernel feature map. Because this feature mapping is computed once for the entire point cloud, generating responses for $m$ distinct topological structures requires only averaging the features of their support vertices and executing a single matrix multiplication. Our main contributions are summarized as follows:


\begin{itemize}
    \item[1)] We formulate topological clustering through a distributional lens, modeling each cluster as an unknown probability distribution approximated by persistent distributions induced from representative cycles. 
    \item[2)] We propose Persistent Cycle Support Representation (PCSR), a scalable framework that operates in input ambient space via distributional kernels and eliminates the need for post-PH Hodge Laplacian computations. 
    \item[3)]  Evaluations on the Topological Clustering Benchmark Suite \cite{grande2025pointlevel} and real-world biological data (Malaria cell atlas \cite{howick2019malaria}) demonstrate that PCSR achieves competitive clustering performance to existing Hodge-based methods while reducing runtime and memory cost.
\end{itemize}

\section{Topological Clustering on Point Cloud}

\label{sec:topological clustering}

Both TPCC \cite{tpcc} and TOPF \cite{grande2025pointlevel} study topological clustering and develop point
representations for this task, but neither
gives an explicit definition. Here we define this task directly.

\begin{definition}[Topological Clustering]
\label{def: topological clustering} Topological clustering is the task of partitioning a point cloud into groups of points, such that each group collectively forms and supports a specific topological structure\footnote{When two distinct topological structures share a substantial number of supporting points, this overlapping region forms an independent group in the partition rather than belonging exclusively to either structure.} in the underlying data space, such as a connected component, a loop, or a higher-dimensional void.

\end{definition}

Sharing a topological structure does not require points to be close to one another or to have similar local neighborhoods.
This distinguishes topological clustering from clustering
based only on density or local geometry \cite{ester1996density,ng2001spectral}. In the following, we model topological cluster as an
unknown distribution and approximate it through persistent distribution induced from the support of representative cycle.







\section{Related Work}
\label{sec:related work}

\noindent\textbf{Representations of Persistence Diagram.}
Persistence landscapes, persistence images, and persistence diagram kernels
transform (birth,death) pairs into vector or kernel representations
\citep{bubenik2015statistical,bubenik2017persistence,adams2017persistenceimages,kusano2016persistence}. These
representations summarize an entire point cloud or compare different point clouds,
but they do not associate topological structures with individual input points. Our goal is different. We do not seek a representation of the persistence diagram
as a whole. Given a point cloud, we aim to build point representation that describes how individual points relate
to each topological structure in a point cloud.

\noindent\textbf{Topological Point Representations.}
Topological information has been used in clustering
and regularizing representations. ToMATo uses 0-dimensional
persistence to merge density modes \cite{tomato}, while
topology-aware losses encourage learned embeddings to preserve selected global
structures \cite{gabrielsson2020topology,moor2020topological}. These methods
can not link each point to topological
structures. TPCC addresses this problem by constructing simplicial complexes
at PH-guided scales, computing Hodge harmonic spaces via eigendecomposition, and pooling
simplex information to points via subspace clustering \citep{tpcc}. In order to improve efficiency, TOPF selects
persistent features after PH and projects their representatives into scale-specific
harmonic spaces \cite{grande2025pointlevel}. Both TOPF and TPCC rely on a two-stage pipeline: PH computation followed by a post-PH Hodge Laplacian stage on the simplex space. PCSR shares the PH computation but discards the dependency on simplex space by constructing the post-PH representation in the input ambient space via persistent distribution, as shown in Table \ref{tab:pcsr-topf-tpcc}.

\begin{table}[h]
\centering
\caption{Post-PH computations of different methods.}
\label{tab:pcsr-topf-tpcc}
\small
\setlength{\tabcolsep}{2.5pt}
\begin{tabular}{|l|c|c|c|}
\hline
 & PCSR (ours)& TOPF \cite{grande2025pointlevel} & TPCC \cite{tpcc} \\
\hline
space & input space & \multicolumn{2}{c|}{simplex space} \\
\hline
operation & \makecell{distributional\\kernel}
          & \makecell{Hodge\\projection}
          & \makecell{Hodge eigendecomp.\\\& subspace clustering} \\
\hline
\end{tabular}
\end{table}

\noindent\textbf{Cluster as Distribution.} Kernel mean embeddings represent a probability distribution by the mean of its feature maps in a Reproducing Kernel Hilbert Space, allowing distributions to be compared without explicit density estimation \cite{smola2007hilbert,ting2020-IDK}. Recent ‘cluster-as-distribution’ methods treat each cluster as samples from an unknown distribution and assign a point by comparing its Dirac distribution with an empirical proxy of each cluster \cite{zhu2023kernel,ting2022point,zhang2025kernel}. PCSR shares this distributional view but operates in a strictly topological setting: the desired partition is determined by underlying topological structures. We therefore construct persistent distributions in the input space, each corresponding a representative cycle of the topological structure. Then a distributional kernel can diffuse each cycle's localized influence across the input space, directly evaluating point-to-structure associations while entirely bypassing simplex space.



\section{Notation and Preliminary}
\label{sec:preliminaries}

\textbf{Point cloud filtration.}
Let $X=\{x_i\}_{i=1}^{n}\subset\mathbb{R}^{d}$ be a point cloud. A filtration \cite{edelsbrunner2000topological} is a nested family of
simplicial complexes \cite{quillen2006homotopical} $\{\mathcal{K}_{\epsilon}\}_{\epsilon\geq 0}$ built on
the vertices of $X$, such that
$\mathcal{K}_{\epsilon}\subseteq\mathcal{K}_{\epsilon'}$ whenever
$\epsilon\leq\epsilon'$. One could use existing Alpha or Vietoris-Rips filtrations \cite{edelsbrunner1994three,vr1995}. Every simplex is represented by the indices of its vertices, which
preserves a direct correspondence between the filtration and the input points.

\noindent\textbf{Persistent homology and representative cycles.}
For a homology dimension $q$, let
$C_q(\mathcal{K}_{\epsilon};\mathbb{F}_2)$ be the vector space of $q$-chains
over $\mathbb{F}_2$, with boundary map $\partial_q$. The corresponding homology
group is $H_q(\mathcal{K}_{\epsilon})
    = \ker \partial_q / \operatorname{im}\partial_{q+1}$ \cite{edelsbrunner2010computational}.


Persistent homology tracks these groups as $\epsilon$ increases and associates
each topological feature $g$ with an interval $[b_g,d_g)$, where $b_g$ and $d_g$
are its birth and death scales and $\ell_g=d_g-b_g$ is its persistence
\cite{edelsbrunner2000topological}, as shown in Figure \ref{fig:protein-demo}a. \textbf{Each (birth,death) pair is referred as a topological feature in persistence diagram.} Let
$\mathcal{G}=\{g_1,\ldots,g_G\}$ denote the topological features.

A representative cycle corresponding to $g$ is a $q$-cycle $    z_g = \sum_{\sigma\in\mathcal{S}_g}\sigma$, where $\mathcal{S}_g$ is the set of simplices with nonzero coefficients in the
cycle. We can map this cycle back to the point cloud through its vertex support $    V_g = \bigcup_{\sigma\in\mathcal{S}_g}\operatorname{vert}(\sigma)
    \subseteq [n]$.

    
The same persistent feature may have different representative cycles, depending on the chosen PH reduction method \cite{obayashi2023stable,bendich2020stabilizing}.
We use the `Involuted' choice in Ripserer \cite{cufar2020ripserer} as the default reduction method and consider 10 more choices in the experiments.

\noindent\textbf{Distributional kernel.}
Given two probability distributions $P$ and $Q$ on $\mathbb{R}^d$, a distributional kernel \citep{smola2007hilbert,ting2020-IDK} measures their similarity via a positive definite point kernel $k: \mathbb{R}^d \times \mathbb{R}^d \to \mathbb{R}$ with an associated $D$-dimensional feature map $\phi: \mathbb{R}^d \to \mathbb{R}^D$ such that $k(x, y) = \langle \phi(x), \phi(y) \rangle$. Each distribution $P$ is mapped to its kernel mean embedding $\mu_{P} = \mathbb{E}_{x \sim P}[\phi(x)] \in \mathbb{R}^D$. 
For a sample set $S$ i.i.d. generated from $P_S$, the embedding can be estimated as the sample mean in RKHS: $\widehat{\mu}_S = \frac{1}{|S|} \sum_{x \in S} \phi(x)$. Evaluating the distributional similarity between a single point $x_i$ (modeled as a Dirac measure $\delta_{x_i}$) and $P_S$ is computed as an inner product in 
RKHS:
$K(\delta_{x_i}, P_S) = \langle \phi(x_i), \widehat{\mu}_S \rangle$. This point-to-distribution similarity is the basic quantity used by PCSR in input ambient space $\mathbb{R}^d$.

\section{Persistent Cycle Support Representation}
\label{sec:pcsr}
PCSR is defined for a given homology dimension $q$. It converts the support of
each representative cycle in dimension $q$ into a distribution and represents every input point by its similarities to these
distributions. The construction has three steps: (1) persistent feature
selection, (2) persistent distribution construction, and (3) building point representation with distributional kernel, as shown in Algorithm \ref{alg:pcsr}. When several homology dimensions are used for topological
clustering, PCSR is applied independently to each dimension and the resulting
feature matrices are concatenated for clustering, as shown in Algorithm \ref{alg:pcsr-clustering}.

\subsection{Persistent Feature Selection}

For a given homology dimension $q$, standard persistent homology reduction yields a set of (birth,death) topological features. We order these features by their persistence lifespans $\ell_i = d_i - b_i$ in non-increasing order, such that $\ell_1 \geq \ell_2 \geq \dots \geq \ell_{G_q}$, where $G_q$ is the number of topological features. To separate prominent global structures from topological noise without relying on manual cluster counts or domain-specific assumptions, we strictly adopt the quotient heuristic introduced by TOPF \cite{grande2025pointlevel}. 

This approach assumes that relevant features are separated from noise by the sharpest drop in persistence. Accordingly, we compute the quotient of adjacent lifespans $r_i = \ell_{i+1} / \ell_i$ and define the cut-off index as the point of maximum drop: $c_q = \arg\min_i r_i$. We then retain the top $m_q$ highly persistent topological features, denoted as $\mathcal{G}_q = \{g_1^{(q)}, \dots, g_{m_q}^{(q)}\}$.

\begin{algorithm}[t]
\caption{Persistent Cycle Support Representation}
\label{alg:pcsr}
  
\begin{algorithmic}[1]
\renewcommand{\algorithmicrequire}{\textbf{Input:}}
\renewcommand{\algorithmicensure}{\textbf{Output:}}
\REQUIRE Point cloud $X\subset\mathbb{R}^d$ ($|X|=n$), homology dimension $q$ and feature map $\phi$ of the kernel function
\ENSURE PCSR feature matrix $F^{(q)}$
\item[]\hspace*{-1.5em} {\textbf{ \textit{PH Stage}:}}
\STATE Compute $q$-dimensional persistent homology of $X$.
\item[] \hspace*{-1.5em}\textbf{ \textit{Post-PH Stage:}}
\STATE Use a quotient heuristic to select persistent topological features
$\mathcal{G}_q=\{g^{(q)}_1,\ldots,g^{(q)}_{m_q}\}$.
\STATE  Compute feature map $\Phi\leftarrow[\phi(x_1)^\top;\ldots;\phi(x_n)^\top]$.
\FOR{each selected persistent feature $g\in\mathcal{G}_q$}
    \STATE Form the representative cycle vertex support $V_g$.
    \STATE Construct the persistent distribution $\widehat{P}_{V_g}$.
    \STATE Compute its embedding $\widehat{\mu}_g$ using
    Equation~\ref{eq:persistent-embedding}.
\ENDFOR
\STATE 
$M^{(q)}\leftarrow[\widehat{\mu}_{g^{(q)}_1},\ldots,
\widehat{\mu}_{g^{(q)}_{m_q}}]$.\hfill{\footnotesize$\triangleright$persistent distribution KMEs}
\STATE $F^{(q)}\leftarrow\Phi M^{(q)}$.\hfill{\footnotesize$\triangleright$compute kernel via inner product}
\RETURN $F^{(q)}$.
\end{algorithmic}
\end{algorithm}

\begin{algorithm}[t]
\caption{Topological Clustering with PCSR}
\label{alg:pcsr-clustering}
\begin{algorithmic}[1]
\renewcommand{\algorithmicrequire}{\textbf{Input:}}
\renewcommand{\algorithmicensure}{\textbf{Output:}}
\REQUIRE Point cloud $X\subset\mathbb{R}^d$ ($|X|=n$), homology dimensions
$\mathcal{Q}=\{q_1,\ldots,q_s\}$, finite point kernel feature map $\phi$ and clustering method $\mathcal{A}$
\ENSURE Every point $x\in X$ is assigned to one of the $k$ clusters in $X_\mathcal{A}$
\FOR{each $q\in \mathcal{Q}$}
    \STATE 
$F^{(q)}\leftarrow\operatorname{PCSR}(X,q,\phi)$.
\ENDFOR
\STATE Concatenate $F\leftarrow
[F^{(q_1)}\mid\cdots\mid F^{(q_s)}]$.
\STATE Assign every point
to one of the k clusters $X_{\mathcal{A}}\leftarrow\mathcal{A}(F)$ 
\end{algorithmic}
\end{algorithm}

\subsection{From Cycle to Persistent Distribution}

For each $g\in\mathcal{G}_q$, we extract the representative cycle $z_g$ returned
during persistent homology reduction and its vertex support $V_g$. We then define persistent distribution.

\begin{definition}[Persistent distribution]
Given a selected persistent feature $g$ with representative cycle vertex
support $V_g$, its corresponding persistent distribution is 
\begin{equation}
    \widehat{P}_{V_g}
    = \frac{1}{|V_g|}\sum_{j\in V_g}\delta_{x_j}.
    \label{eq:persistent-distribution}
\end{equation}
\end{definition}

This formulation transforms the representative cycles in simplex space into distributions in input space.



\noindent \textbf{Implicit Topological Smoothing.} A fundamental challenge in existing topological point representation is that algebraically valid representative cycles are geometrically sparse and often form a thin wireframe of the true underlying topological structure. TOPF \cite{grande2025pointlevel} addresses this geometric sparsity by computing the Hodge Laplacian to diffuse the localized signal across the entire simplex space into a dense harmonic representative. PCSR achieves this smoothing effect implicitly. By representing the sparse cycle as a distribution, the subsequent distributional kernel comparison propagates the cycle's structural influence across the data manifold. This mechanism interpolates the topological response for points far from the algebraic cycle and captures the dense structural cluster by operating on the input ambient space instead of simplex space.


\subsection{Build Point Representation}

Let $k$ and $\phi$ be the point kernel and feature map defined in
Section~\ref{sec:preliminaries}. For a selected feature $g$, the embedding of
its persistent distribution $P_{V_g}$ is
\begin{equation}
    \widehat{\mu}_g
    = \frac{1}{|V_g|}\sum_{j\in V_g}\phi(x_j).
    \label{eq:persistent-embedding}
\end{equation}
The response of point $x_i$ to this distribution is $    F^{(q)}(x_i,g)
    = K(\delta_{x_i},\widehat{P}_{V_g})
    = \left\langle\phi(x_i),\widehat{\mu}_g\right\rangle_{\mathcal{H}}
    = \frac{1}{|V_g|}\sum_{j\in V_g}k(x_i,x_j).$ A large value of $F^{(q)}(i,g)$ means that $x_i$ is distributionally close to the
support of persistent feature $g$. PCSR is not tied to a particular choice of
$k$. Our experiments use the Isolation Distributional Kernel as a finite-dimensional, data-dependent
choice \citep{ting2020-IDK}. Another positive semi-definite point kernel
can be substituted without changing the construction.

Collecting the responses to all selected persistent distributions gives the
PCSR feature vector in homology dimension $q$:
\begin{equation}
    f_i^{(q)}
    = \left(F^{(q)}(x_i,g^{(q)}_1),\ldots,
      F^{(q)}(x_i,g^{(q)}_{m_q})\right)
    \in\mathbb{R}^{m_q},
\end{equation}
for point $x_i$, and the complete dimension-specific matrix
$F^{(q)}=[(f_1^{(q)})^\top;\ldots;(f_n^{(q)})^\top]
\in\mathbb{R}^{n\times m_q}$.
For a kernel with a finite feature map
$\phi:\mathbb{R}^{d}\rightarrow\mathbb{R}^{D}$, let
$\Phi\in\mathbb{R}^{n\times D}$ contain the feature maps of all input points
and let
$M^{(q)}=[\widehat{\mu}_{g^{(q)}_1},\ldots,
\widehat{\mu}_{g^{(q)}_{m_q}}]\in\mathbb{R}^{D\times m_q}$ be the KMEs of persistent distributions. The
representation can be obtained by standard matrix multiplication:
\begin{equation}
    F^{(q)}=\Phi M^{(q)}.
    \label{eq:pcsr-matrix}
\end{equation}
This
matrix multiplication form is the implementation used by PCSR. Points forming the same
topological structure are expected to have similar response profiles. Algorithm~\ref{alg:pcsr} summarizes PCSR.

For a set of homology dimensions
$\mathcal{Q}=\{q_1,\ldots,q_s\}$, we compute one PCSR matrix for each dimension
and concatenate them by columns: $    F
    = \left[F^{(q_1)}\mid\cdots\mid F^{(q_s)}\right]
    \in\mathbb{R}^{n\times m},$
where $m=\sum_{q\in\mathcal{Q}}m_q$. The rows of $F$ are the final point representations used for unsupervised topological
clustering, as shown in Algorithm~\ref{alg:pcsr-clustering}. We consider $k$-means or spectral clustering as clustering head $\mathcal{A}$.


\subsection{Low-Rank Point Representation}
\label{sec:pcsr-interpretation}

PCSR compares points through their responses to persistent distributions. For
a finite kernel feature map, let
$M=[M^{(q_1)}\mid\cdots\mid M^{(q_s)}]\in\mathbb{R}^{D\times m}$ collect
the embeddings of all selected persistent distributions. With these
distributions fixed, the concatenated feature vector is
$f(x)=M^\top\phi(x)$. Let $    A=MM^\top
    =\sum_{q\in\mathcal{P}}M^{(q)}(M^{(q)})^\top$ and $\Delta\phi=\phi(x)-\phi(y)$, the squared distance between two PCSR
feature vectors is then $    \|f(x)-f(y)\|_2^2
    =\Delta\phi^\top A\Delta\phi.$ This shows that PCSR distance is a weighted distance in the original kernel feature space, where the matrix $A$ reweights the space based on the  persistent distributions.


PCSR can induce the following topological point kernel:
\begin{equation}
    k_{\mathrm{PCSR}}(x,y)
    =f(x)^\top f(y)
    =\phi(x)^\top A\phi(y).
    \label{eq:pcsr-induced-kernel}
\end{equation}
Since $A$ is positive semidefinite, this is a positive semidefinite kernel. For a dataset of $n$ points, its Gram matrix is $FF^\top=\Phi A\Phi^\top \in \mathbb{R}^{n \times n}$. This Gram matrix exhibits a strict low-rank structure ($\mathrm{rank} \leq m \ll n$). PCSR therefore provides a compact, low-rank representation.

\begin{table*}[t]
\centering
\setlength{\aboverulesep}{0pt}
    \setlength{\belowrulesep}{0pt}
\caption{Quantitative performance comparison. PCSR, TOPF and TPCC use alpha complex, given the low ambient dimensionality of TCBS. \textbf{PCSR and TOPF utilize identical representative cycles extracted from the same PH}. We ran each
algorithm 20 times and list the mean Adjusted Rand Index (ARI) with standard deviation. Most stds caused by the initialization of SC and $k$-means are less than $0.001$. So here we do not report stds unless the feature construction has randomness factor, such as PCSR (randomness in kernel) and TPCC (random initialization of intermediate subspace clustering method). Normalized Mutual Information (NMI) results are in Appendix.}
\label{tab:exp6_combined_ari}
\resizebox{\textwidth}{!}{%
\vbox{\offinterlineskip
\hbox{%
\begin{tabular}{lcccccccc>{\columncolor{gray!20}}c >{\columncolor{gray!20}}c}
\toprule
\multirow{2}{*}{Dataset} & \multicolumn{2}{c}{TPCC (default scale)} & \multicolumn{2}{c}{TPCC (tuned scale)} & \multicolumn{2}{c}{TOPF} & \multicolumn{2}{c}{PCSR (Density KME)} & \multicolumn{2}{c}{\cellcolor{gray!20}PCSR (Ours)} \\
\cmidrule(lr){2-3} \cmidrule(lr){4-5} \cmidrule(lr){6-7} \cmidrule(lr){8-9} \cmidrule(lr){10-11}
& $k$-means & SC & $k$-means & SC & $k$-means & SC & $k$-means & SC & $k$-means & SC \\
\midrule
4Spheres & $0.805_{\pm 0.100}$ & $0.703_{\pm 0.205}$ & $0.657_{\pm 0.032}$ & $0.604_{\pm 0.101}$ & $0.802$ & $0.835$ & $0.400_{\pm 0.045}$ & $0.409_{\pm 0.056}$ & $\mathbf{0.965_{\pm 0.008}}$ & $0.965_{\pm 0.007}$ \\
Ellipses & $0.247_{\pm 0.068}$ & $0.047_{\pm 0.077}$ & $0.559_{\pm 0.000}$ & $0.568_{\pm 0.000}$ & $\mathbf{0.967}$ & $\mathbf{0.967}$ & $0.663_{\pm 0.018}$ & $0.661_{\pm 0.015}$ & $0.795_{\pm 0.008}$ & $0.826_{\pm 0.021}$ \\
4Circle+Grid & $0.165_{\pm 0.054}$ & $0.016_{\pm 0.018}$ & $0.707_{\pm 0.134}$ & $0.598_{\pm 0.252}$ & $0.800$ & $0.750$ & $0.889_{\pm 0.002}$ & $0.880_{\pm 0.003}$ & $0.828_{\pm 0.022}$ & $0.824_{\pm 0.013}$ \\
HalvedCircle & $0.475_{\pm 0.067}$ & $0.090_{\pm 0.114}$ & $0.852_{\pm 0.020}$ & $0.799_{\pm 0.019}$ & $0.730$ & $0.723$ & $0.367_{\pm 0.107}$ & $0.368_{\pm 0.109}$ & $\mathbf{0.916_{\pm 0.011}}$ & $0.908_{\pm 0.017}$ \\
2Spheres2Circles & $0.604_{\pm 0.003}$ & $0.141_{\pm 0.000}$ & $0.820_{\pm 0.069}$ & $0.803_{\pm 0.185}$ & $\mathbf{0.947}$ & $0.944$ & $0.524_{\pm 0.068}$ & $0.508_{\pm 0.090}$ & $0.933_{\pm 0.004}$ & $0.945_{\pm 0.004}$ \\
SphereInCircle & $0.853_{\pm 0.001}$ & $0.034_{\pm 0.000}$ & $0.853_{\pm 0.000}$ & $0.854_{\pm 0.000}$ & $0.974$ & $0.968$ & $0.545_{\pm 0.182}$ & $0.590_{\pm 0.064}$ & $0.984_{\pm 0.005}$ & $\mathbf{0.989_{\pm 0.004}}$ \\
Spaceship & $0.424_{\pm 0.078}$ & $0.051_{\pm 0.075}$ & $0.731_{\pm 0.007}$ & $0.631_{\pm 0.127}$ & $\mathbf{0.927}$ & $0.922$ & $0.654_{\pm 0.024}$ & $0.610_{\pm 0.012}$ & $0.735_{\pm 0.040}$ & $0.773_{\pm 0.036}$ \\
\midrule
Mean & $0.510$ & $0.155$ & $0.740$ & $0.694$ & $0.878$ & $0.873$ & $0.577$ & $0.575$ & $0.879$ & $\mathbf{0.890}$ \\
\bottomrule
\end{tabular}%
}
\hbox{%
\begin{tabular}{lccccccccccccc}
Dataset & ToMATo & $k$-means & SC & DBSCAN & AgC & OPTICS & MeanShift & AP & Geo & Isomap & PointNet & WSDesc & DGCNN \\
\midrule
4Spheres & $0.375$ & $0.385$ & $0.369$ & $0.245$ & $0.450$ & $0.084$ & $0.410$ & $0.279$ & $0.369$ & $0.390$ & $0.382$ & $0.357$ & $0.545$ \\
Ellipses & $0.612$ & $0.553$ & $0.255$ & $0.701$ & $0.517$ & $0.645$ & $0.616$ & $0.641$ & $0.231$ & $0.575$ & $0.436$ & $0.516$ & $0.683$ \\
4Circle+Grid & $0.860$ & $0.891$ & $0.904$ & $\mathbf{0.963}$ & $0.887$ & $0.927$ & $0.927$ & $0.904$ & $0.904$ & $0.812$ & $0.819$ & $0.481$ & $0.944$ \\
HalvedCircle & $0.198$ & $0.216$ & $0.237$ & $0.194$ & $0.199$ & $0.118$ & $0.235$ & $0.223$ & $0.237$ & $0.239$ & $0.231$ & $0.315$ & $0.360$ \\
2Spheres2Circles & $0.866$ & $0.473$ & $0.697$ & $0.942$ & $0.508$ & $0.868$ & $0.835$ & $0.119$ & $0.697$ & $0.459$ & $0.622$ & $0.201$ & $0.769$ \\
SphereInCircle & $0.710$ & $0.014$ & $0.343$ & $0.865$ & $0.292$ & $0.810$ & $0.573$ & $0.237$ & $0.343$ & $0.443$ & $0.177$ & $0.984$ & $0.745$ \\
Spaceship & $0.536$ & $0.422$ & $0.275$ & $0.544$ & $0.469$ & $0.424$ & $0.384$ & $0.487$ & $0.275$ & $0.409$ & $0.260$ & $0.424$ & $0.517$ \\
\midrule
Mean & $0.594$ & $0.422$ & $0.440$ & $0.636$ & $0.475$ & $0.554$ & $0.569$ & $0.413$ & $0.437$ & $0.475$ & $0.418$ & $0.468$ & $0.652$ \\
\bottomrule
\end{tabular}%
}
}%
}
\end{table*}

\begin{figure*}[t]
    \centering
    \includegraphics[width=.9\textwidth]{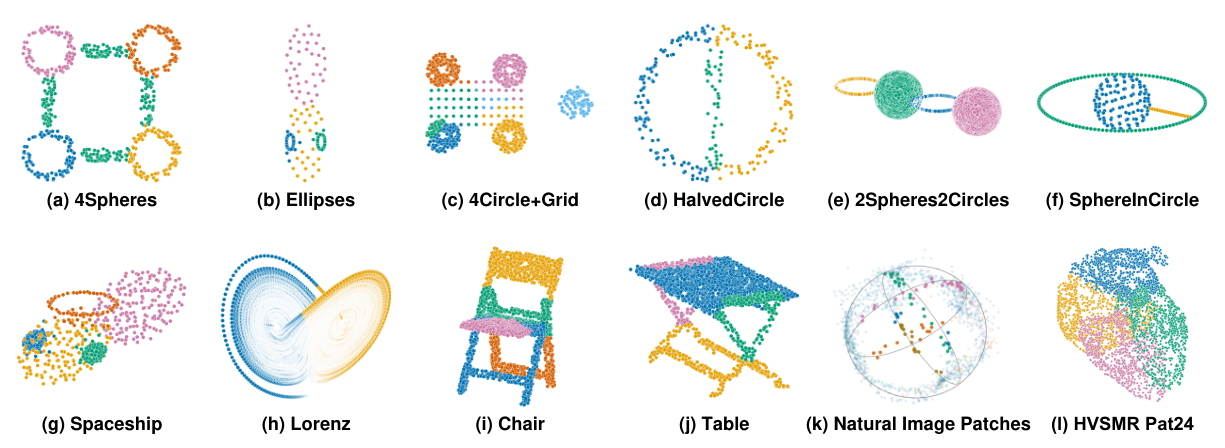}
    \caption{Clustering outcome of using PCSR+$k$-means on TCBS (a--g), Lorenz attractor (h), two CAD point clouds in ShapeNet dataset \cite{Yi16} (i--j), natural image patches (k) and the HVSMR Pat24 point cloud of a human heart \cite{pace2024hvsmr} (l). The natural image patches are embedded into $\mathbb{R}^3$ (from $\mathbb{R}^8$) using Fermat-based MDS \cite{IPH,davison2000multidimensional} for visualization.
    The gray curves in (k) illustrate the identified  `three circle' structure \cite{carlsson2008local}. PCSR uses Rips complex in the original $\mathbb{R}^8$ space in (k) and alpha complex in the rest datasets.}
    \label{fig:pcsr_clustering_atlas}
\end{figure*}

\subsection{Complexity Analysis}

\subsubsection{Time Complexity}
Let $N$ be the total number of simplices in the filtration, $n$ the number of input points, and $D$ the dimension of a finite kernel feature map (e.g., computing $\Phi$ for the Isolation Kernel \cite{ting2020-IDK} with parameters $T, \psi$ costs $O(T\psi dn)$). The total number of selected persistent structures is $m = \sum_{q \in \mathcal{Q}} m_q$. PCSR computation is divided into two following stages.

\noindent\textbf{(1) PH Stage.} This stage is shared by TPCC, TOPF and PCSR. Standard PH reduction requires $O(N^3)$ time in the worst case \cite{zomorodian2004computing}. While we utilize the Alpha complex \cite{edelsbrunner1994three} to bound the simplex count $N$ by $O(n^{\lceil d/2 \rceil})$, it is commonly restricted to low-dimensional data like $d\leq 3$. As $d$ increases, constructing the Delaunay triangulation
can become costly, making the Vietoris--Rips (VR) complex a natural
alternative based on pairwise distances. VR complexes can still
contain many simplices. This makes the simplex-free post-PH stage in PCSR critical for scalability.


\noindent\textbf{(2) Post-PH Stage.} Computing kernel feature map takes $O(T\psi dn)$. Constructing the persistent distribution embeddings requires $O(D \sum_{q \in Q} \sum_{g \in \mathcal{G}_q} |V_g|)$ operations. Computing the final dimension-specific matrices via matrix multiplication costs $O(Dmn)$. Thus, the overall post-PH time complexity of PCSR is $    O(\boldsymbol{T\psi dn}+D \sum_{q \in Q} \sum_{g \in \mathcal{G}_q} |V_g| + Dmn)$, where the first term dominates.

Unlike Hodge-based methods that must iteratively solve large-scale sparse linear systems (e.g., TOPF) or perform expensive eigendecompositions (e.g., TPCC) on $N_q \gg n$ simplices, \emph{PCSR operates in input space, avoiding the first dependency on simplex space.} Although PCSR's complexity mathematically scales with the structural complexity $m$, our distributional view fundamentally simplifies the computation. By formulating each representative cycle as a persistent distribution, constructing its representation naturally reduces to a simple mean embedding, merely averaging vertex features. Combined with a single $O(Dmn)$ matrix multiplication, these operations are computationally trivial. Since $m$ is typically very small ($m \ll n \ll N_q$), the computational cost of this simplex-free topological aggregation is practically negligible. \emph{Consequently, the leading term of the post-PH stage is dominated almost entirely by the initial kernel feature map $O(T\psi dn)$, rendering the empirical dependency on structural complexity negligible, as shown in Figure \ref{fig:protein-demo}e.}
\subsubsection{Space Complexity}

In the PH stage, storing the filtration requires $O(N)$ memory. In the post-PH stage, Hodge-based methods suffer from extreme memory overhead, as they must instantiate and operate on massive $N_q \times N_q$ Laplacian matrices. In contrast, PCSR only needs to store the initial kernel feature map $\Phi$ and the final point representation $F$, requiring merely $O(n(D + m))$ memory. By entirely bypassing the simplex space, PCSR has lower memory cost.
\section{Experiments}

\subsection{Topological Point Cloud Clustering Benchmark}
In Table \ref{tab:exp6_combined_ari}, we evaluate the performance of PCSR on the Topological Clustering Benchmark Suite (TCBS) \citep{grande2025pointlevel}, consisting of seven point clouds with significant topological structures. Under the same hyperparameter budget, we compare PCSR with topological representations TOPF and TPCC\footnote{TPCC (default scale) uses a frozen protocol of selecting the scale as the birth time of the most persistent topological feature, which is the same as that in TPCC official code. TPCC (tuned scale) is our non-official implementation with human-selected scale that tries to capture all the persistent topological features. It should be interpreted as a tuned upper-bound variant. The tuned scales are visualized in the Appendix.} directly, with fixed clustering method $\mathcal{A}$ as $k$-means or Spectral Clustering (SC). We also include Topological Mode Analysis Tool clustering (ToMATo) \citep{tomato} and classical clustering algorithms: $k$-means, SC, DBSCAN, Agglomerative Clustering (AgC), OPTICS, MeanShift and Affinity Propagation (AP). Following \cite{grande2025pointlevel}, we also include geometry-based method Geo, which clusters using 12-dimensional point geometric features
extracted by {\texttt{pgeof}} \cite{pgeof2023} with SC and manifold-based method Isomap, which clusters the distance matrix produced by Isomap using $k$-medoids. We also conduct SC on deep representations from pretrained PointNet\citep{qi2017pointnet}, WSDesc\citep{li2022wsdesc} and DGCNN\citep{wang2019dynamic}. Detailed experimental settings are given in the Appendix.

\begin{figure}[t]
    \centering
\includegraphics[width=\linewidth]{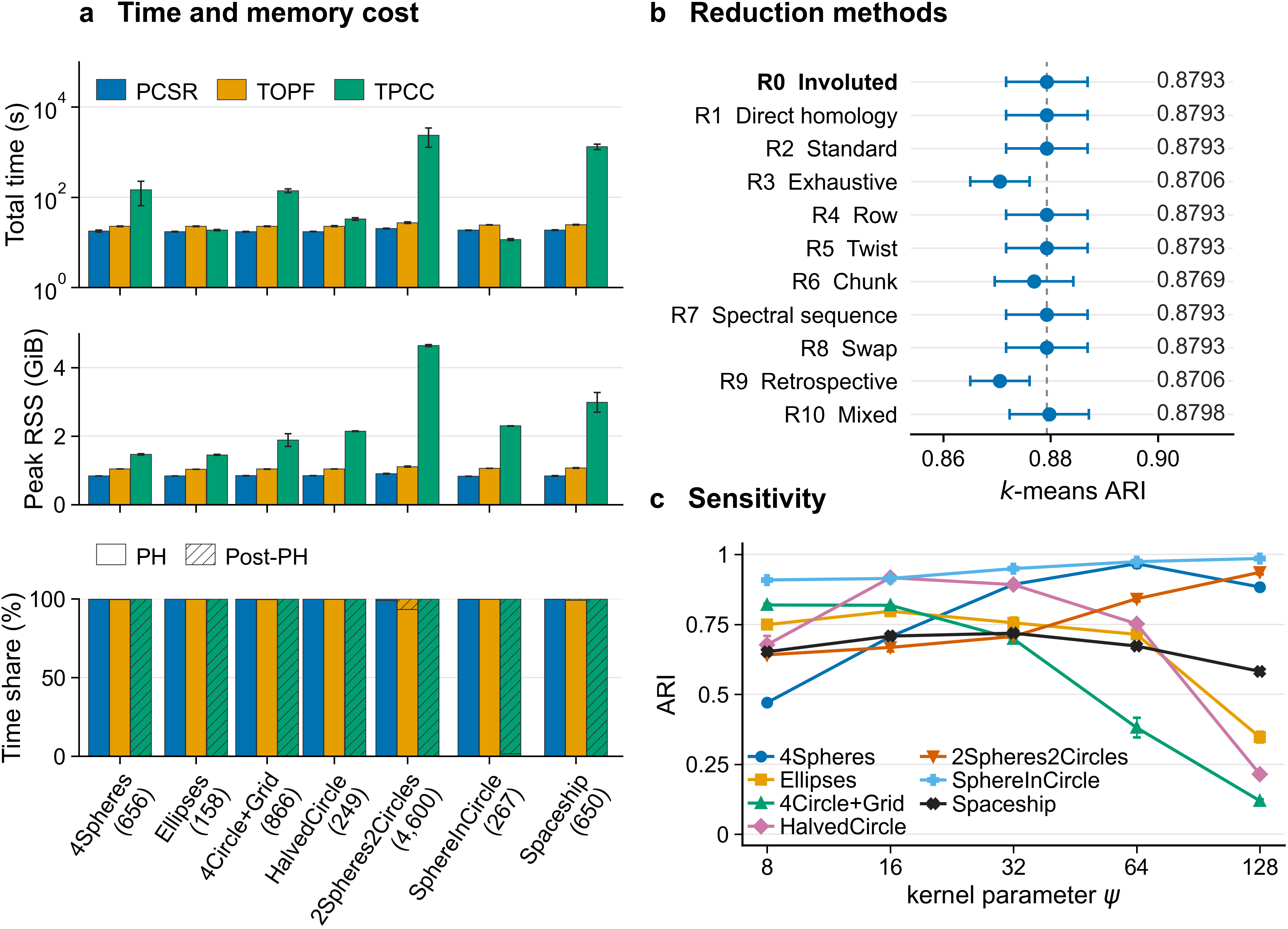
    }
    \caption{
(a) Feature construction time (its stage composition) and peak memory cost.
(b)Mean $k$-means ARI of PCSR on TCBS using 11 PH reduction methods. (c) Sensitivity analysis.
    }
    \label{fig:TCBS-time-memory}
\end{figure}

In the topological clustering task, PCSR achieves comparable performance to TOPF. PCSR outperforms TPCC, ToMATo, other non-topological clustering methods and deep representations. This confirms that PCSR is an effective topological point representation. Sensitivity analysis is given in Figure \ref{fig:TCBS-time-memory}c. While PCSR achieves competitive results across most TCBS datasets, it underperforms DBSCAN on the \textit{4Circle+Grid} dataset. This occurs because the grid introduces numerous local micro cycles that mildly interfere with the extraction of global topological features, whereas DBSCAN simply exploits the dataset's explicit density gaps. A detailed analysis of the weaker performance on the \textit{Ellipses} and \textit{Spaceship} datasets is provided in the Appendix.

As visualized in Figure \ref{fig:pcsr_clustering_atlas}, we demonstrate the clustering results on TCBS datasets (a--g). PCSR isolates fundamental topological structures, effectively separating multiple independent loops (e.g., \textit{4Spheres}) and spherical voids (e.g., \textit{2Spheres2Circles}). Beyond TCBS, we evaluate PCSR on four real-world datasets in Figure \ref{fig:pcsr_clustering_atlas}: the Lorenz attractor, CAD models \cite{Yi16}, natural image patches\cite{carlsson2008local}, and HVSMR Pat24 heart point cloud \cite{pace2024hvsmr}. For the CAD datasets, the clustering intentionally deviates from conventional semantic part segmentation. Instead, PCSR partitions the points strictly based on their global topological roles. On the Chair, PCSR largely preserves the seat surface and upper back as coherent groups while splitting the leg-and-brace frame. On the Table, it separates the central tabletop and lower frame, with lateral support clusters extending onto adjacent tabletop regions. For the natural image patches (k), PCSR identifies the classic `three-circle' model of high-contrast patches \cite{carlsson2008local}. The primary circle corresponds to linear intensity
gradients of varying orientations, and the two secondary circles correspond
to quadratic polynomials in $x$ and $y$ axes, respectively. In HVSMR Pat24, the four clusters correspond to the left and right atria and ventricles.




\noindent\textbf{Effect of representative cycle supports.} Under identical kernel configurations, replacing KME of persistent distributions (line 4-7 in Algorithm \ref{alg:pcsr}) with density-based KME prototypes \cite{zhang2025kernel} (which construct empirical distributions over local dense neighborhoods rather than global topological cycles) degrades clustering performance on most TCBS datasets (except \textit{4Circle+Grid}). This controlled comparison validates the necessity and effectiveness of our persistent distribution prototypes for topological clustering.

\noindent\textbf{Effect of PH reduction methods.} Figure \ref{fig:TCBS-time-memory}b shows that PCSR achieves similar mean ARI across 11 reduction methods\footnote{We compare two Ripserer.jl modes, Involuted and Direct Homology.
Involuted uses persistent cohomology to guide cycle recovery, while Direct
Homology reduces the boundary matrix directly~\cite{cufar2020ripserer,cufar2023involuted}.
The PHAT variants include Standard, Row, Twist, Chunk, and Spectral Sequence
reduction~\cite{bauer2017phat}, as well as Exhaustive reduction, which applies
additional pivot eliminations~\cite{morozov2025persistent}, and the
sparsity-oriented Swap, Retrospective, and Mixed
variants~\cite{bauer2024keeping}.}. Seven methods, including the default Involuted reduction, yield identical vertex supports and an average ARI of $0.88$. Exhaustive and Retrospective change the vertex supports and lower the average to 0.87, while Chunk and Mixed remain close to the default. Overall, Involuted is a competitive default on TCBS. Visualization of the selected representative cycles is given in the Appendix.

\subsection{Scalability Analysis}


In Figure \ref{fig:TCBS-time-memory}, on small TCBS datasets, runtime is dominated by the PH stage for PCSR and TOPF, but by the post-PH stage for TPCC.  PCSR and TOPF demonstrate significant computational advantages over TPCC. PCSR and TOPF perform comparably, with PCSR holding only a marginal edge in resource consumption.

\begin{figure}[h]
    \centering
    \includegraphics[width=\linewidth]{
        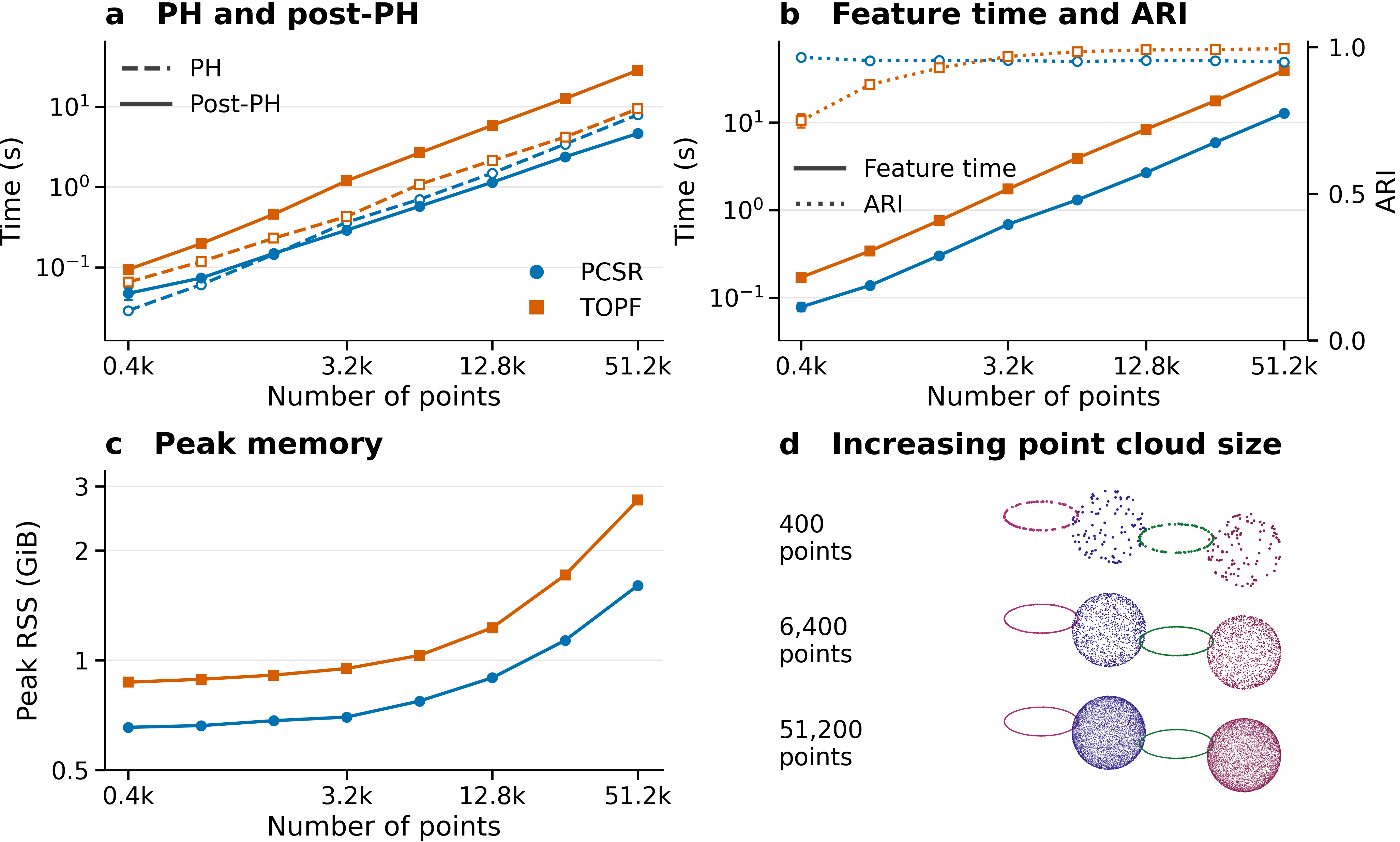
    }
    \caption{(a) PH and post-PH processing time; (b) runtime and ARI; (c) peak memory; and (d) 2Spheres2Circles dataset. Variability across runs is small, so error bars are obscured by markers.
    }
    \label{fig:scale-up-size}
\end{figure}

\begin{figure}[h]
    \centering
    \includegraphics[width=\linewidth]{
        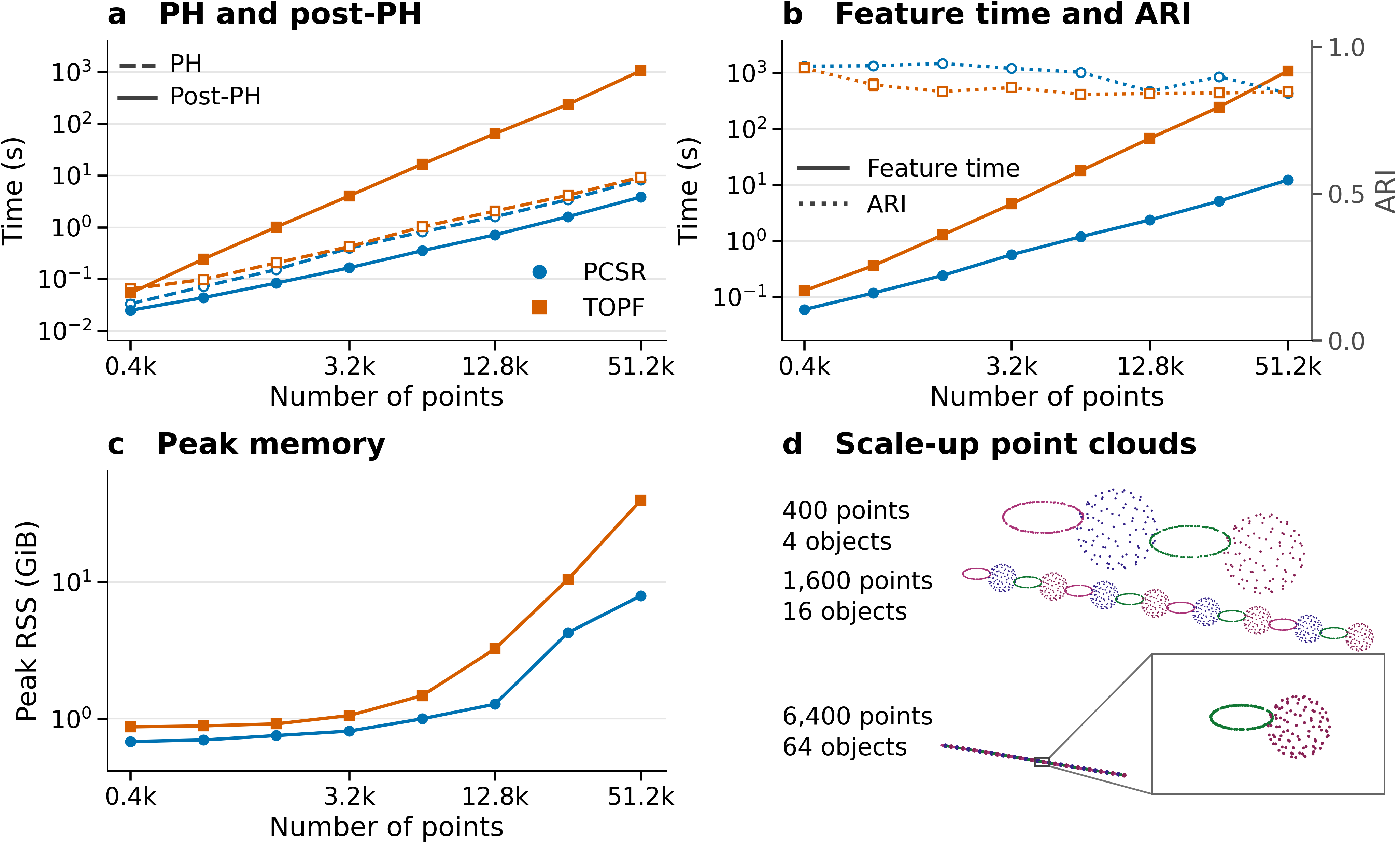
    }
    \caption{(a) PH and post-PH processing time; (b) pipeline runtime and ARI; (c) peak memory; and (d) 3D dataset examples with a repeated circle--sphere structure.  
    }
    \label{fig:scale-up-structure}
\end{figure}

While the TCBS benchmark validates basic clustering effectiveness, its limited scale obscures the severe computational bottlenecks inherent in Hodge-based methods. To rigorously evaluate scalability, we conduct two controlled experiments\footnote{We omit TPCC from these large-scale evaluations, as its computation is already prohibitive even at small scale.} on  \textit{2Spheres2Circles} with clustering head $k$-means. Specifically, Figure \ref{fig:scale-up-size} scales the point cloud size while maintaining a fixed structural complexity, whereas Figure \ref{fig:scale-up-structure} scales the structural complexity (the number of underlying topological features) under a fixed point density.



\noindent\textbf{Scaling Point Cloud Size (Figure \ref{fig:scale-up-size}).} As shown in Figure \ref{fig:scale-up-size}a, while the shared PH computation scales almost linearly, TOPF's post-PH time expands rapidly, sitting an order of magnitude higher than PCSR. PCSR's post-PH stage is linear with a lower peak memory (Figure \ref{fig:scale-up-size}c). Notably, regarding clustering performance (Figure \ref{fig:scale-up-size}b), PCSR not only remains highly competitive at large scales but clearly outperforms TOPF when the point count is small. This advantage is a direct benefit of our distributional formulation.

\noindent\textbf{Scaling Structural Complexity (Figure \ref{fig:scale-up-structure}).} As the number of topological structures increase, TOPF's post-PH time becomes quadratic, whereas PCSR keeps linear with comparable ARI (Figure \ref{fig:scale-up-structure}a\&b). TOPF incurs up to half an order of magnitude higher peak memory than PCSR (Figure \ref{fig:scale-up-structure}c).



In summary, by bypassing the simplex space with a distributional view, PCSR overcomes the computational bottleneck without sacrificing clustering performance.





\begin{figure}[t]
    \centering
    \includegraphics[width=.9\linewidth]{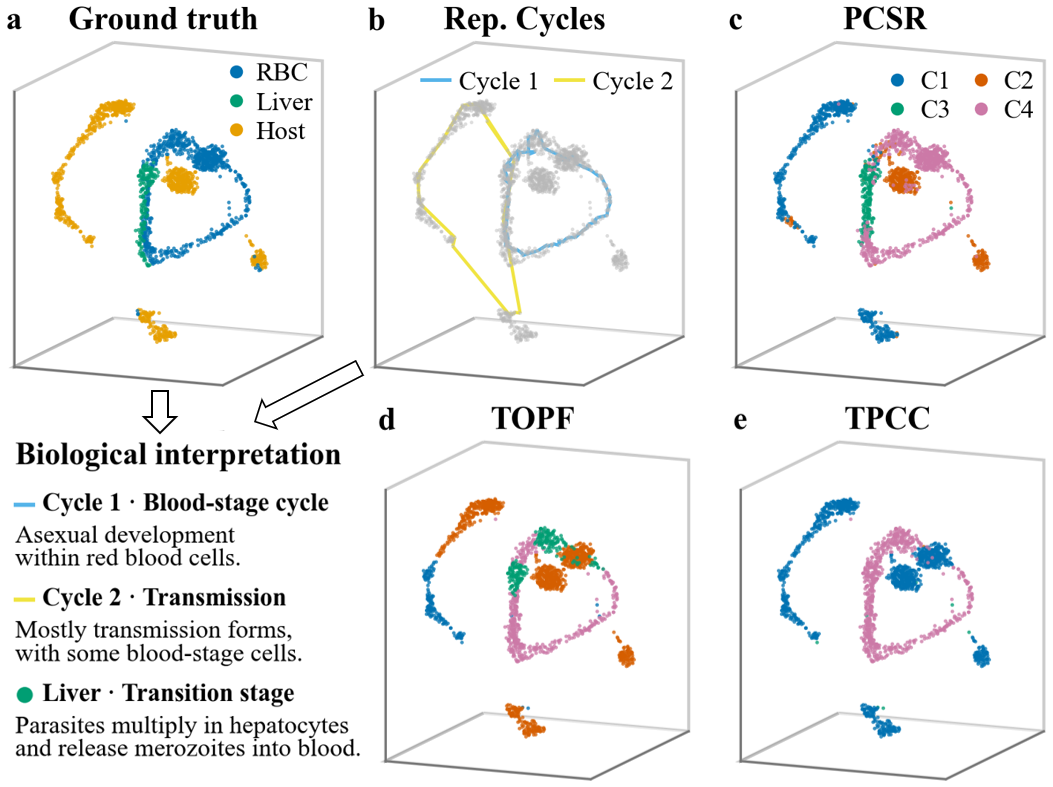}
    \caption{
    (a) Ground truth label of parasite life cycle groups. RBC: asexual blood stages; Liver: replication in hepatocytes; Host: transmission-associated stages.
    (b) Two representative cycles extracted by PCSR.
    {(c--e)} Clustering results. 
    All panels share the same 3d UMAP coordinates. UMAP is only for visualization.
    }
    \label{fig:malaria_full_comparison}
\end{figure}

\subsection{Extension to High-Dimensional Space}


Previous experiments focus on low-dimensional point clouds that uses the Alpha complex. Extending to high-dimensional spaces renders it computationally prohibitive, necessitating the VR complex. We evaluate this regime using a 1000-point version\footnote{We downsample 2S2C from its original 4600 points because constructing the VR complex on the full dataset triggers an out-of-memory (OOM) failure even during the standard PH computation stage.} of the \textit{2Spheres2Circles} (2S2C) dataset in $\mathbb{R}^{100}$ and the Malaria dataset \cite{howick2019malaria} ($1787\times5156$). While such point counts are modest for standard vision tasks, the combinatorial explosion of their high-dimensional VR complexes poses a severe large-scale computational challenge.

\begin{table}[h]
\centering
\caption{Comparison on the 2Spheres2Circles and Malaria dataset. TPCC takes more time for PH computation for using gudhi \cite{maria2014gudhi} as PH backend instead of Ripserer \cite{cufar2020ripserer} like PCSR and TOPF.}
\label{tab:rips100_malaria_comparison}
\small
\setlength{\tabcolsep}{2pt}
\begin{tabular}{@{}llccc@{}}
\toprule
\multirow{2}{*}{Dataset}
  & \multirow{2}{*}{Method}
  & \multirow{2}{*}{ARI $\uparrow$}
  & Total/Post-PH
  & \multirow{2}{*}{Peak RSS (GiB) $\downarrow$} \\
  & & & time (s) $\downarrow$ & \\
\midrule
\multirow{3}{*}{\textit{2S2C}}
  & PCSR & \textbf{0.87} & \textbf{23.60/0.28} & \textbf{1.71} \\
  & TOPF & 0.78 & 54.51/24.75 & 2.99 \\
  & TPCC & 0.70 & 1277.50/1241.32 & 8.23 \\
\midrule
\multirow{3}{*}{\textit{Malaria}}
  & PCSR & \textbf{0.55} & \textbf{27.45/6.87} & \textbf{1.02} \\
  & TOPF & 0.31 & 3009.83/2979.20 & 79.84 \\
  & TPCC & 0.43 & 776.42/320.13 & 20.62 \\
\bottomrule
\end{tabular}
\end{table}

In Table \ref{tab:rips100_malaria_comparison}, PCSR achieves the highest ARI while requiring less post-PH effort. In Figure \ref{fig:malaria_full_comparison}, PCSR identifies two representative cycles associated with asexual blood-stage development and transmission. Cluster C3 captures most liver stage parasites, which multiply in hepatocytes before initiating blood-stage infection. TOPF and TPCC mix liver stage parasites with other life cycle groups.

\section{Conclusion}
We introduced Persistent Cycle Support Representation (PCSR) for scalable topological clustering. By formulating topological structures as distributions, PCSR decouples feature construction from simplex space. This simplex-free design replaces Hodge Laplacian computations with cheap kernel mean embeddings, overcoming the computational bottleneck due to simplex expansion and structural complexity. Experiments show PCSR has competitive clustering performance while reducing time and memory usage.


\noindent\textbf{Limitations.} While PCSR eliminates post-PH bottlenecks, initial PH extraction on dense complexes can still have high time and memory costs. Accelerating PH is an orthogonal research direction. PCSR will scale alongside advanced PH solvers. Further details (e.g., robustness, kernel selection, ablation study and theoretical analysis) are in Appendix. In summary, by bridging topological expressiveness and computational scalability, PCSR facilitates the application of topological data analysis to large-scale point cloud datasets.




{
    \small
    \bibliographystyle{ieeenat_fullname}
    \bibliography{main}

@inproceedings{ting2020-IDK,
  title={Isolation Distributional Kernel: A New Tool for Kernel based Anomaly Detection},
  author={Kai Ming Ting and Xu, Bi-Cun and Washio, Takashi and Zhou, Zhi-Hua},
  booktitle={Proceedings of ACM SIGKDD International Conference on Knowledge Discovery and Data Mining},
  pages={198--206},
  year={2020}
}

@article{adams2017persistenceimages,
  title={Persistence images: A stable vector representation of persistent homology},
  author={Adams, Henry and Emerson, Tegan and Kirby, Michael and Neville, Rachel and Peterson, Chris and Shipman, Patrick and Chepushtanova, Sofya and Hanson, Eric and Motta, Francis and Ziegelmeier, Lori},
  journal={Journal of Machine Learning Research},
  volume={18},
  year={2017}
}

@article{kusano2016persistence,
  title={Persistence weighted Gaussian kernel for topological data analysis},
  author={Kusano, Genki and Hiraoka, Yasuaki and Fukumizu, Kenji},
  journal={International Conference on Machine Learning},
  year={2016}
}

@inproceedings{zomorodian2004computing,
author = {Zomorodian, Afra and Carlsson, Gunnar},
title = {Computing Persistent Homology},
year = {2004},
booktitle = {Proceedings of Annual Symposium on Computational Geometry},
pages = {347–356},
numpages = {10},
}

@inproceedings{vr1995,
  title={On the Vietoris--Rips Complexes and a Cohomology Theory for Metric Spaces},
  author={Hausmann, Jean-Claude},
  booktitle={Prospects in topology: proceedings of a conference in honor of William Browder},
  number={138},
  pages={175},
  year={1995},
  organization={Princeton University Press}
}

@article{carlsson2008local,
  title={On the local behavior of spaces of natural images},
  author={Carlsson, Gunnar and Ishkhanov, Tigran and De Silva, Vin and Zomorodian, Afra},
  journal={International Journal of Computer Vision},
  volume={76},
  number={1},
  pages={1--12},
  year={2008},
}

@INPROCEEDINGS{edelsbrunner2000topological,
  author={Edelsbrunner, H. and Letscher, D. and Zomorodian, A.},
  booktitle={Proceedings of Annual Symposium on Foundations of Computer Science}, 
  title={Topological persistence and simplification}, 
  year={2000}
  }

@article{bubenik2015statistical,
author = {Bubenik, P.},
year = {2015},
month = {01},
pages = {77-102},
title = {Statistical topological data analysis using persistence landscapes},
volume = {16},
journal = {Journal of Machine Learning Research}
}

@article{IPH,
  title={Intrinsic persistent homology via density-based metric learning},
  author={Fern{\'a}ndez, Ximena and Borghini, Eugenio and Mindlin, Gabriel and Groisman, Pablo},
  journal={Journal of Machine Learning Research},
  volume={24},
  number={75},
  pages={1--42},
  year={2023}
}

@article{PDstable1,
  title={Persistence stability for geometric complexes},
  author={Chazal, Fr{\'e}d{\'e}ric and De Silva, Vin and Oudot, Steve},
  journal={Geometriae Dedicata},
  volume={173},
  number={1},
  pages={193--214},
  year={2014},
  publisher={Springer}
}

@inproceedings{PDstable2,
  title={Stability of persistence diagrams},
  author={Cohen-Steiner, David and Edelsbrunner, Herbert and Harer, John},
  booktitle={Proceedings of the twenty-first Annual Symposium on Computational Geometry},
  pages={263--271},
  year={2005}
}

@article{tomato,
author = {Chazal, Fr\'{e}d\'{e}ric and Guibas, Leonidas J. and Oudot, Steve Y. and Skraba, Primoz},
title = {Persistence-Based Clustering in Riemannian Manifolds},
year = {2013},
volume = {60},
number = {6},
journal = {Journal of the ACM},
month = {11},
articleno = {41},
numpages = {38},
}

@article{tpcc,
author = {Grande, Vincent P. and Schaub, Michael T.},
title = {Topological point cloud clustering},
year = {2023},
journal = {International Conference on Machine Learning}
}

@article{bubenik2017persistence,
  title={A persistence landscapes toolbox for topological statistics},
  author={Bubenik, Peter and D{\l}otko, Pawe{\l}},
  journal={Journal of Symbolic Computation},
  volume={78},
  pages={91--114},
  year={2017},
  publisher={Elsevier}
}

@inproceedings{qi2017pointnet,
  title={Pointnet: Deep learning on point sets for 3d classification and segmentation},
  author={Qi, Charles R and Su, Hao and Mo, Kaichun and Guibas, Leonidas J},
  booktitle={Proceedings of the IEEE conference on computer vision and pattern recognition},
  pages={652--660},
  year={2017}
}

@inproceedings{smola2007hilbert,
  title={A Hilbert space embedding for distributions},
  author={Smola, Alex and Gretton, Arthur and Song, Le and Sch{\"o}lkopf, Bernhard},
  booktitle={International conference on algorithmic learning theory},
  pages={13--31},
  year={2007},
  organization={Springer}
}

@article{lim2020hodge,
  title={Hodge Laplacians on Graphs},
  author={Lim, Lek-Heng},
  journal={SIAM Review},
  volume={62},
  number={3},
  pages={685--715},
  year={2020},
  publisher={Society for Industrial and Applied Mathematics}
}

@article{schaub2020random,
  title={Random walks on simplicial complexes and the normalized Hodge 1-Laplacian},
  author={Schaub, Michael T and Benson, Austin R and Horn, Paul and Lippner, Gabor and Jadbabaie, Ali},
  journal={SIAM Review},
  volume={62},
  number={2},
  pages={353--391},
  year={2020},
  publisher={SIAM}
}

@inproceedings{
grande2025pointlevel,
title={Point-Level Topological Representation Learning on Point Clouds},
author={Vincent Peter Grande and Michael T Schaub},
booktitle={Forty-second International Conference on Machine Learning},
year={2025},
url={https://openreview.net/forum?id=zkGfPYAM5D}
}

@article{edelsbrunner1994three,
  title={Three-dimensional alpha shapes},
  author={Edelsbrunner, Herbert and M{\"u}cke, Ernst P},
  journal={ACM Transactions On Graphics (TOG)},
  volume={13},
  number={1},
  pages={43--72},
  year={1994},
  publisher={ACM New York, NY, USA}
}

@book{quillen2006homotopical,
  title={Homotopical algebra},
  author={Quillen, Daniel G},
  year={2006},
  publisher={Springer}
}

@article{wang2019dynamic,
  title={Dynamic graph cnn for learning on point clouds},
  author={Wang, Yue and Sun, Yongbin and Liu, Ziwei and Sarma, Sanjay E and Bronstein, Michael M and Solomon, Justin M},
  journal={ACM Transactions on Graphics (tog)},
  volume={38},
  number={5},
  pages={1--12},
  year={2019},
  publisher={Acm New York, NY, USA}
}

@article{belkin2003laplacian,
  title={Laplacian eigenmaps for dimensionality reduction and data representation},
  author={Belkin, Mikhail and Niyogi, Partha},
  journal={Neural computation},
  volume={15},
  number={6},
  pages={1373--1396},
  year={2003},
  publisher={MIT Press}
}

@article{coifman2006diffusion,
  title={Diffusion maps},
  author={Coifman, Ronald R and Lafon, St{\'e}phane},
  journal={Applied and computational harmonic analysis},
  volume={21},
  number={1},
  pages={5--30},
  year={2006},
  publisher={Elsevier}
}

@article{wasserman2018topological,
  title={Topological data analysis},
  author={Wasserman, Larry},
  journal={Annual review of statistics and its application},
  volume={5},
  number={2018},
  pages={501--532},
  year={2018},
  publisher={Annual Reviews}
}

@article{kschonsak2022structural,
  title={Structural architecture of the human NALCN channelosome},
  author={Kschonsak, Marc and Chua, Han Chow and Weidling, Claudia and Chakouri, Nourdine and Noland, Cameron L and Schott, Katharina and Chang, Timothy and Tam, Christine and Patel, Nidhi and Arthur, Christopher P and others},
  journal={Nature},
  volume={603},
  number={7899},
  pages={180--186},
  year={2022},
  publisher={Nature Publishing Group UK London}
}

@article{ting2022point,
author = {Ting, Kai Ming and Wells, Jonathan R. and Zhu, Ye},
title = {Point-Set Kernel Clustering},
year = {2023},
issue_date = {May 2023},
publisher = {IEEE Educational Activities Department},
address = {USA},
volume = {35},
number = {5},
issn = {1041-4347},
journal = {IEEE Trans. on Knowl. and Data Eng.},
month = may,
pages = {5147–5158},
numpages = {12}
}

@article{zhu2023kernel,
  title={Kernel-based clustering via isolation distributional kernel},
  author={Zhu, Ye and Ting, Kai Ming},
  journal={Information Systems},
  volume={117},
  pages={102212},
  year={2023},
  publisher={Elsevier}
}

@article{li2022wsdesc,
author = {Li, Lei and Fu, Hongbo and Ovsjanikov, Maks},
title = {WSDesc: Weakly Supervised 3D Local Descriptor Learning for Point Cloud Registration},
year = {2023},
issue_date = {July 2023},
publisher = {IEEE Educational Activities Department},
address = {USA},
volume = {29},
number = {7},
issn = {1077-2626},
journal = {IEEE Transactions on Visualization and Computer Graphics},
month = jul,
pages = {3368–3379},
numpages = {12}
}

@article{howick2019malaria,
  title={The Malaria Cell Atlas: Single parasite transcriptomes across the complete Plasmodium life cycle},
  author={Howick, Virginia and Russell, Andrew and Andrews, Tallulah and Heaton, Haynes and Reid, Adam and Natarajan, Kedar and Butungi, Hellen and Metcalf, Tom and Verzier, Lisa and Rayner, Julian and others},
  journal={Science},
  volume={365},
  number={6455},
  year={2019}
}

@inproceedings{
damrich2024persistent,
title={Persistent Homology for High-dimensional Data Based on Spectral Methods},
author={Sebastian Damrich and Philipp Berens and Dmitry Kobak},
booktitle={The Thirty-eighth Annual Conference on Neural Information Processing Systems},
year={2024},
url={https://openreview.net/forum?id=ARV1gJSOzV}
}

@article{ting2026achieve,
  title={How to Achieve the Intended Aim of Deep Clustering Now, without Deep Learning},
  author={Ting, Kai Ming and Xu, Wei-Jie and Zhang, Hang},
  journal={arXiv preprint arXiv:2602.05749},
  year={2026}
}

@inproceedings{gabrielsson2020topology,
  title={A topology layer for machine learning},
  author={Gabrielsson, Rickard Br{\"u}el and Nelson, Bradley J and Dwaraknath, Anjan and Skraba, Primoz},
  booktitle={International Conference on Artificial Intelligence and Statistics},
  pages={1553--1563},
  year={2020},
  organization={PMLR}
}

@inproceedings{moor2020topological,
  title={Topological autoencoders},
  author={Moor, Michael and Horn, Max and Rieck, Bastian and Borgwardt, Karsten},
  booktitle={International conference on machine learning},
  pages={7045--7054},
  year={2020},
  organization={PMLR}
}

@article{obayashi2023stable,
  title={Stable volumes for persistent homology},
  author={Obayashi, Ippei},
  journal={Journal of Applied and Computational Topology},
  volume={7},
  number={4},
  pages={671--706},
  year={2023},
  publisher={Springer}
}

@article{bendich2020stabilizing,
  title={Stabilizing the unstable output of persistent homology computations},
  author={Bendich, Paul and Bubenik, Peter and Wagner, Alexander},
  journal={Journal of Applied and Computational Topology},
  volume={4},
  number={2},
  pages={309--338},
  year={2020},
  publisher={Springer}
}

@article{zhang2025kernel,
title = {Kernel-bounded clustering: Achieving the objective of spectral clustering without eigendecomposition},
journal = {Artificial Intelligence},
volume = {350},
pages = {104440},
year = {2026},
issn = {0004-3702},
author = {Hang Zhang and Kai Ming Ting and Ye Zhu}
}

@incollection{davison2000multidimensional,
  title={Multidimensional scaling},
  author={Davison, Mark L and Sireci, Stephen G},
  booktitle={Handbook of applied multivariate statistics and mathematical modeling},
  pages={323--352},
  year={2000},
  publisher={Elsevier}
}

@article{Yi16,
Author = {Li Yi and Vladimir G. Kim and Duygu Ceylan and I-Chao Shen and Mengyan Yan and Hao Su and Cewu Lu and Qixing Huang and Alla Sheffer and Leonidas Guibas},
Journal = {SIGGRAPH Asia},
Title = {A Scalable Active Framework for Region Annotation in 3D Shape Collections},
Year = {2016}}

@article{pace2024hvsmr,
  title={HVSMR-2.0: A 3D cardiovascular MR dataset for whole-heart segmentation in congenital heart disease},
  author={Pace, Danielle F and Contreras, Hannah TM and Romanowicz, Jennifer and Ghelani, Shruti and Rahaman, Imon and Zhang, Yue and Gao, Patricia and Jubair, Mohammad Imrul and Yeh, Tom and Golland, Polina and others},
  journal={Scientific Data},
  volume={11},
  number={1},
  pages={721},
  year={2024},
  publisher={Nature Publishing Group UK, London}
}

@article{cufar2020ripserer,
  title={Ripserer. jl: flexible and efficient persistent homology computation in julia},
  author={{\v{C}}ufar, Matija},
  journal={Journal of Open Source Software},
  volume={5},
  number={54},
  pages={2614},
  year={2020}
}

@article{cufar2023involuted,
  title={Fast computation of persistent homology representatives with involuted persistent homology},
  author={{\v{C}}ufar, Matija and Virk, {\v{Z}}iga},
  journal={arXiv preprint arXiv:2105.03629},
  year={2021}
}

@InProceedings{morozov2025persistent,
  author =	{Morozov, Dmitriy and Skraba, Primoz},
  title =	{{Persistent (Co)Homology in Matrix Multiplication Time}},
  booktitle =	{41st International Symposium on Computational Geometry (SoCG 2025)},
  pages =	{68:1--68:16},
  series =	{Leibniz International Proceedings in Informatics (LIPIcs)},
  ISBN =	{978-3-95977-370-6},
  ISSN =	{1868-8969},
  year =	{2025},
  volume =	{332},
  editor =	{Aichholzer, Oswin and Wang, Haitao},
  publisher =	{Schloss Dagstuhl -- Leibniz-Zentrum f{\"u}r Informatik},
  address =	{Dagstuhl, Germany},
  URL =		{https://drops.dagstuhl.de/entities/document/10.4230/LIPIcs.SoCG.2025.68},
  URN =		{urn:nbn:de:0030-drops-232204},
  doi =		{10.4230/LIPIcs.SoCG.2025.68}
}

@article{bauer2024keeping,
title = "Keeping it sparse: Computing Persistent Homology revisited",
author = "Ulrich Bauer and Bin Masood, Talha and Barbara Giunti and Guillaume Houry and Michael Kerber and Abhishek Rathod",
year = "2024",
doi = "10.57717/cgt.v3i1.50",
language = "English",
volume = "3",
pages = "6:1--6:26",
journal = "Computing in Geometry and Topology",
issn = "2750-7823",
publisher = "Freie Universit{\"a}t Berlin",
number = "1",
}

@article{bauer2017phat,
  title={Phat--persistent homology algorithms toolbox},
  author={Bauer, Ulrich and Kerber, Michael and Reininghaus, Jan and Wagner, Hubert},
  journal={Journal of symbolic computation},
  volume={78},
  pages={76--90},
  year={2017},
  publisher={Elsevier}
}

@misc{pgeof2023,
  author       = {Loic Landrieu and others},
  title        = {{Point Geometric Features (pgeof)}},
  year         = {2025},
  note         = {GitHub repository, version 0.3.4}
}

@inproceedings{ester1996density,
  title={A density-based algorithm for discovering clusters in large spatial databases with noise},
  author={Ester, Martin and Kriegel, Hans-Peter and Sander, J{\"o}rg and Xu, Xiaowei and others},
  booktitle={kdd},
  volume={96},
  number={34},
  pages={226--231},
  year={1996}
}

@article{ng2001spectral,
  title={On spectral clustering: Analysis and an algorithm},
  author={Ng, Andrew and Jordan, Michael and Weiss, Yair},
  journal={Advances in neural information processing systems},
  volume={14},
  year={2001}
}

@book{edelsbrunner2010computational,
  title={Computational topology: an introduction},
  author={Edelsbrunner, Herbert and Harer, John},
  year={2010},
  publisher={American Mathematical Soc.}
}

@inproceedings{maria2014gudhi,
  title={The gudhi library: Simplicial complexes and persistent homology},
  author={Maria, Cl{\'e}ment and Boissonnat, Jean-Daniel and Glisse, Marc and Yvinec, Mariette},
  booktitle={International congress on mathematical software},
  pages={167--174},
  year={2014},
  organization={Springer}
}
}
\clearpage
\appendix
\section{Experimental Settings}
\label{appendix:exp setting}

All methods used in the experiments were run on a workstation equipped with an Intel Core i7-12700K CPU, 128 GB of RAM, and an NVIDIA GeForce RTX 3060 GPU with 12 GB of VRAM. The host machine ran Windows 10 Pro 22H2, with Linux-based experiments executed under Ubuntu 22.04.5 LTS via WSL2.


\subsection{Notes on Persistent Homology Backends}
In our computational efficiency evaluations (e.g., Table 3), we explicitly decouple the total execution time into the Persistent Homology (PH) extraction phase and the subsequent post-PH processing phase. It is crucial to clarify that the temporal overhead of the PH extraction phase is heavily dictated by the underlying software backend adopted by each method's official implementation.

Specifically, both PCSR and the TOPF baseline leverage \textit{Ripserer}~\cite{cufar2020ripserer} as their primary PH backend. Ripserer is a highly optimized library. It employs advanced computational strategies such as implicit complex representations, persistent cohomology optimizations, and lock-free data structures, making it exceptionally fast and memory-efficient for standard point cloud filtrations.

In contrast, the official implementation of TPCC relies on the \textit{GUDHI} library~\cite{maria2014gudhi}. While \textit{GUDHI} is a comprehensive, foundational, and highly versatile library in Topological Data Analysis (supporting a wide array of complexes including Alpha, Cubical, and generic Simplex Trees), its standard complex construction and reduction pipeline typically incurs a higher computational and memory overhead compared to the specialized cohomology optimizations found in \textit{Ripserer}.

\textbf{According to our results in main paper, the significantly longer total execution times observed for TPCC are due to both this backend discrepancy and fundamental algorithmic bottleneck within TPCC's post-PH stage.} By isolating the ``Post-PH Time,'' we establish a strictly fair, backend-agnostic case. This isolation ensures that the speedups reported for PCSR over methods like TOPF are purely attributed to the intrinsic computational superiority of our continuous ambient kernel smoothing compared to solving large-scale sparse Hodge Laplacian systems.

\subsection{ Setting on Malaria dataset} 
\begin{figure}[h]
    \centering
\includegraphics[width=.99\linewidth]
    {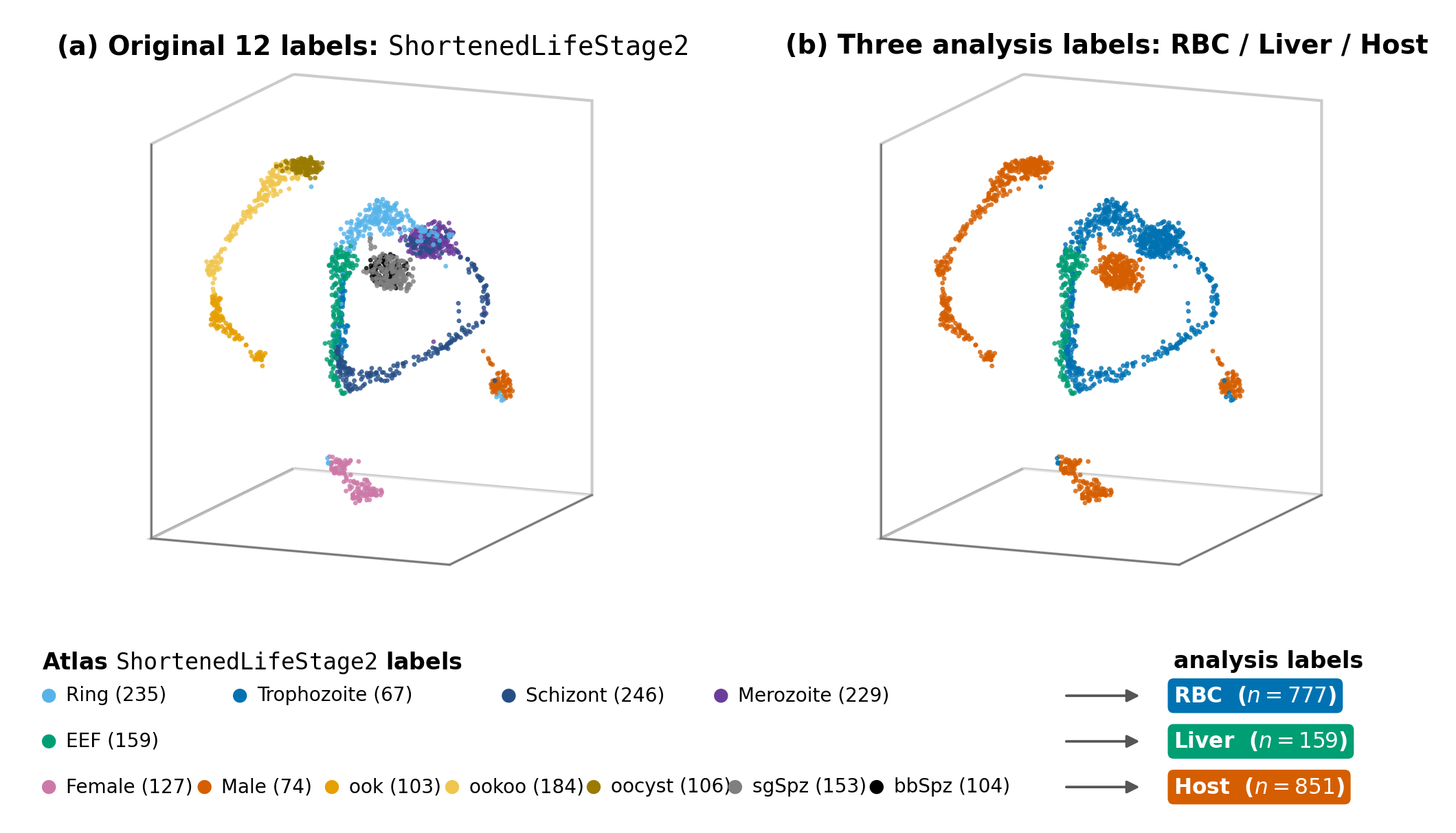}
    \caption{
    Biological annotations of the Malaria Cell Atlas dataset \citep{howick2019malaria}.
    Both panels visualize the same 1787 cells using an identical frozen
    three-dimensional UMAP embedding.
    (a): the 12 original cell-stage annotations from the metadata column
    \texttt{ShortenedLifeStage2}.
    Right: the three analysis-level biological compartments obtained by
    consolidating the original annotations.
    RBC comprises Ring, Trophozoite, Schizont, and Merozoite cells
    ($n=777$); Liver comprises exo-erythrocytic-form cells
    ($n=159$); and Host comprises Female and Male gametocytes,
    ookinete, ookinete/oocyst, oocyst, gland-sporozoite, and
    injected-sporozoite cells ($n=851$).
    The correspondence between the original annotations and the three
    analysis labels is shown at the bottom.
    }
    \label{fig:malaria-label-mapping}
\end{figure}

The Malaria Cell Atlas contains 1787 individual \textit{Plasmodium} cells annotated with 12 original developmental stages in the metadata column \texttt{ShortenedLifeStage2} \citep{howick2019malaria}. For analysis, we consolidate these stages into three biologically meaningful compartments in Figure \ref{fig:malaria-label-mapping}. The \textbf{RBC} compartment includes Ring, Trophozoite, Schizont, and Merozoite cells and represents the asexual replication cycle inside red blood cells. During this cycle, merozoites invade red blood cells, develop through the ring and trophozoite stages, replicate as schizonts, and are released to initiate a new round of infection. The \textbf{Liver} compartment contains exoerythrocytic form cells and represents parasite growth and replication within liver cells after sporozoite invasion and before the establishment of blood infection. The \textbf{Host} compartment includes Female and Male gametocytes, ookinete, ookinete and oocyst transitional cells, oocyst, gland sporozoite, and injected sporozoite cells. These stages describe the sexual development and transmission process that connects the mammalian host and the mosquito vector, from gametocyte uptake and fertilization in the mosquito to sporozoite production and inoculation into the next mammalian host. The resulting RBC, Liver, and Host compartments contain 777, 159, and 851 cells, respectively. These three compartments are derived analysis labels.

For the malaria dataset, we follow \cite{damrich2024persistent} and use diffusion distance ($t=64,k=15$) in VR filtration to compute PH. TOPF and POCR use auto-selected topological feature in the PD. TPCC use a selected scale for Hogde construction, as shown in Figure \ref{fig:tpcc_alpha_tuned_scales_mal}.
A full-data TOPF run on the Malaria dataset took approximately an hour.
Given this computational cost, we used the default settings recommended by
Grande and Schaub \cite{grande2025pointlevel}, with interpolation coefficient $\lambda=0.3$ and
harmonic representative threshold $\delta=0.07$. For PCSR, we used a deafult choice for isolation distributional kernel: $t=200,\psi=16$.

For the malaria dataset, we applied the same downstream clustering procedure
to the features produced by PCSR, TOPF, and TPCC for all 1787 cells.
For each method, we standardized each feature across cells to zero mean and
unit variance, then performed agglomerative hierarchical clustering using
cosine distance and complete linkage. Complete linkage defines the distance
between two clusters as the maximum pairwise distance between their cells.
We cut the resulting hierarchy at four clusters for all three methods.

\begin{figure}[h]
    \centering
\includegraphics[width=.99\linewidth]
    {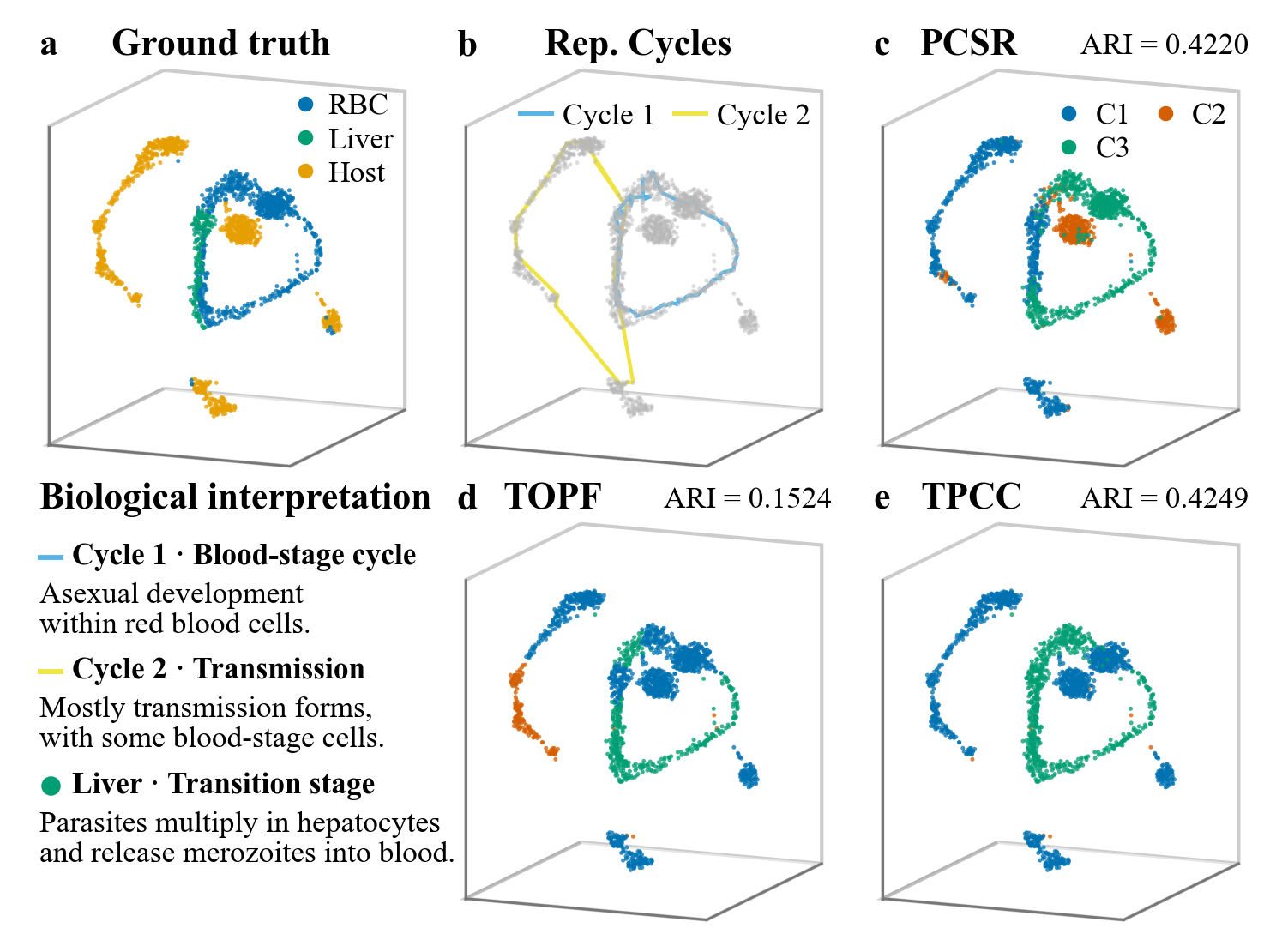}
    \caption{
    Clustering results on Malaria dataset when cluster number $k=3$.
    }
    \label{fig:mal_k3}
\end{figure}

For the \textit{Malaria} dataset, we empirically observe that setting the number of clusters to $k=3$ yields biologically uninterpretable partitions across all evaluated methods, with Adjusted Rand Index (ARI) scores universally falling below $0.5$, as shown in Figure \ref{fig:mal_k3}. To ensure meaningful structural discovery, we elevate the cluster count to $k=4$ for this specific dataset.

\subsection{Setting of scale-up test with increasing structural complexity}
\label{appendix:scale-up setting}
We construct the scale-up benchmark from the TCBS 2Spheres2Circles dataset ($n=4600$), which contains two spheres and two circles. We first obtain a base cloud of 400 points by deterministically sampling 100 points from each object. At each scale, we append translated copies of the complete base cloud along the $x$ axis, using the width of the base cloud as the translation distance and introducing no additional gap. The number of copies is doubled from $1$ to $128$, producing point clouds with $400$, $800$, $1{,}600$, $3{,}200$, $6{,}400$, $12{,}800$, $25{,}600$, and $51{,}200$ points. For $c$ copies, the resulting dataset contains $4c$ objects with $\beta_1=2c$ and $\beta_2=2c$. Thus, this experiment increases the number of points, objects, and topological structures simultaneously, rather than merely increasing the sampling density of a fixed structure. 

For evaluations across different structural complexities, we select the oracle hyperparameter that yields the highest Adjusted Rand Index (ARI) at each scale.
Note that for computational profiling (runtime and peak memory), all methods are evaluated under their default parameter configurations. This profiling protocol provides a consistent computational reference across data scales. For PCSR, tuning the kernel hyperparameters leaves the PH stage unchanged and preserves the asymptotic dependence of representation-construction costs on $n$ and $m$ when these hyperparameters are treated as fixed constants. Their effects on actual runtime and memory usage are evaluated separately in Section \ref{appendix:para-time}.

\subsection{Hyperparameter settings for TCBS}

\paragraph{PCSR \& TOPF.}We use dataset-specific Oracle hyperparameter selection for both PCSR and
TOPF. The Oracle search uses only the ground-truth labels of five tuning
seeds, while all reported results are evaluated on 20
disjoint test seeds. For PCSR, we search the Isolation Distribution
Kernel subsample size over
$\psi\in\{8,16,32,64,128\}$ with fixed number of partitions $t=200$. For TOPF, we fix $\lambda=0.3$ and search
$\delta\in\{0.05,0.06,0.07,0.08,0.09\}$. Thus, both methods evaluate five
candidate configurations per dataset. The configuration with the highest
mean $k$-means ARI on the tuning seeds is selected. PCSR breaks ties using mean
NMI, median feature construction time, and then the smaller $\psi$. TOPF
breaks ties using mean NMI, feature construction time, proximity to the
default $\delta=0.07$, and then the smaller $\delta$. The selected
configuration is frozen and shared by both $k$-means and Spectral Clustering.  All
clustering methods ($k$-means \& Spectral Clustering) use the ground-truth number of clusters.


\begin{figure*}[t]
    \centering
    \includegraphics[width=.8\textwidth]{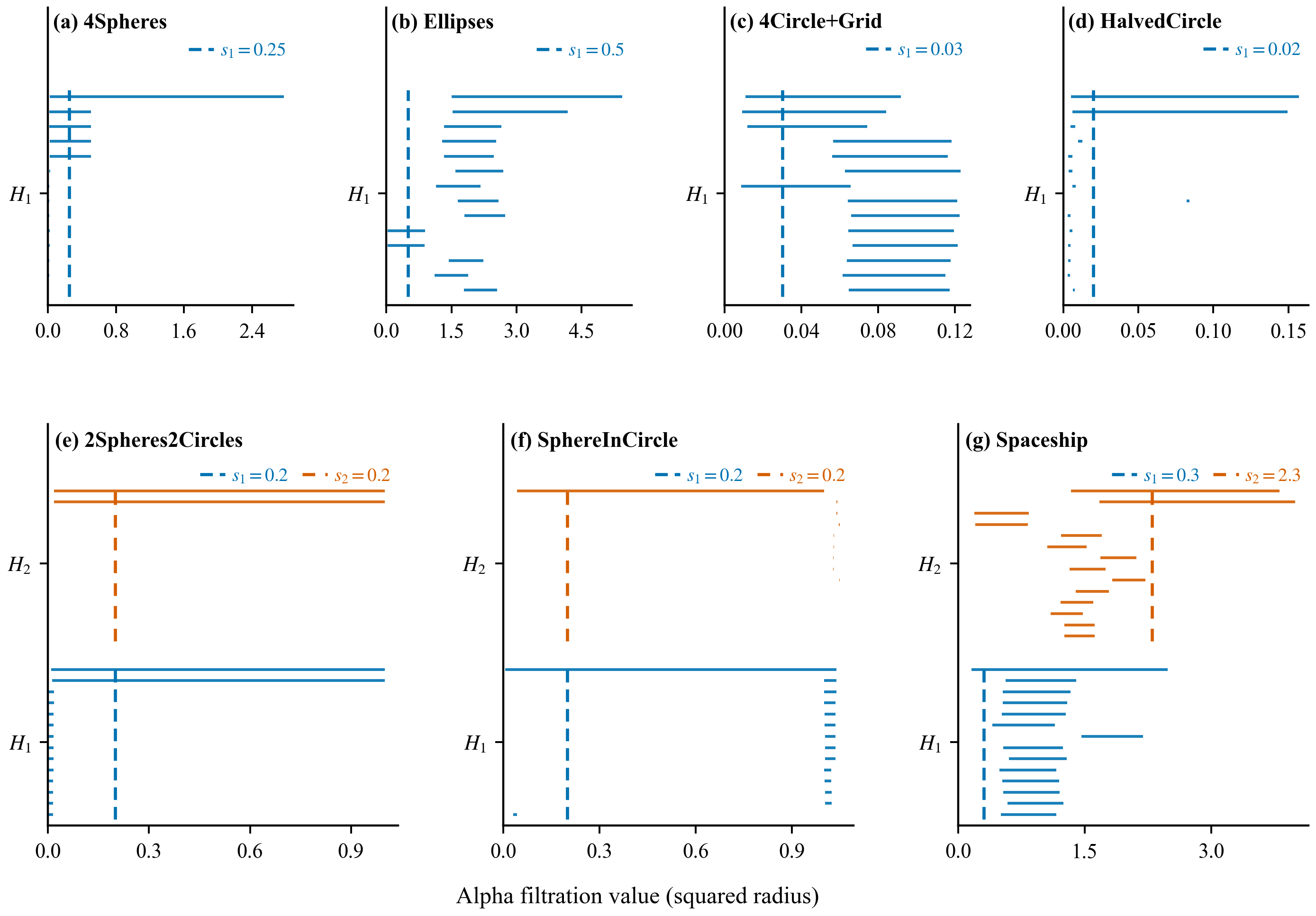}
    \caption{Dimension-wise scale selection for TPCC (tuned scale) in TCBS. Each panel shows up to 14 of the most persistent finite Alpha complex intervals for each homology dimension. Colored dashed segments mark the frozen manual scale $s_q$ within its corresponding $H_q$ block (squared-radius units). At each $s_q$, TPCC constructs the $q$-dimensional Hodge features and concatenates the resulting point signatures across dimensions.}
\label{fig:tpcc_alpha_tuned_scales}
\end{figure*}

\begin{figure}[h]
    \centering
    \includegraphics[width=\linewidth]{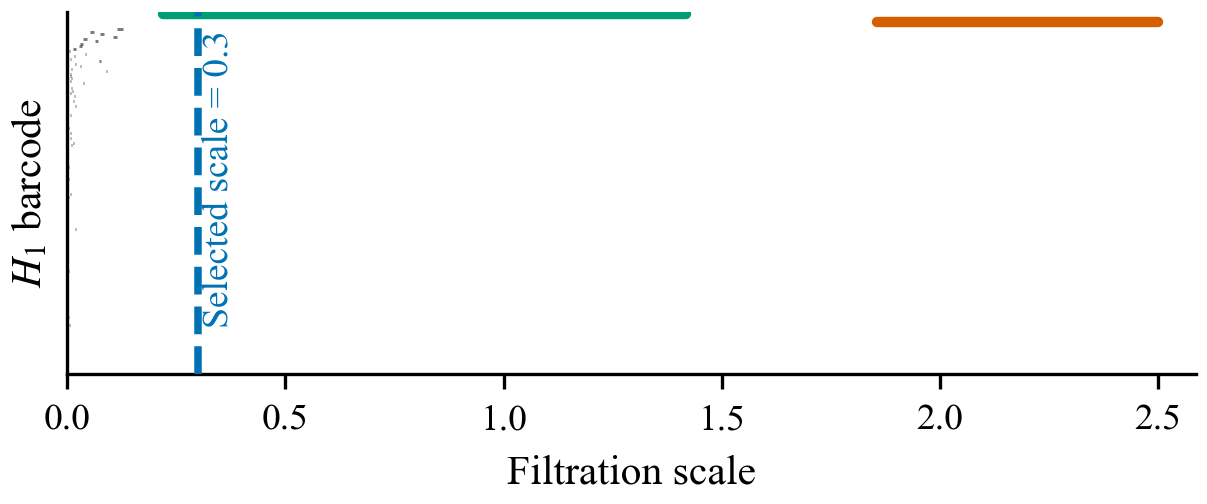}
    \caption{Scale selection for TPCC in the Malaria dataset. There is no scale that can capture the two cycles at the same time. So here we choose scale 0.3 to capture the more persistent cycle.}
\label{fig:tpcc_alpha_tuned_scales_mal}
\end{figure}

\paragraph{TPCC (default scale).} Following the released {{TPCC SphereInCircle implementation}} \cite{tpcc}, we select the filtration scale directly from persistent homology. For each active homology dimension \(q\), we identify the interval \([b_q,d_q)\) with maximum persistence \(d_q-b_q\) and retain its birth \(b_q\). We then construct the Rips complex used by TPCC at \(\epsilon=\max_q b_q\). Consequently, neither ground truth labels nor a dataset-specific target number of bars enters scale selection. We compute the same Hodge null space using a numerically stable shift invert eigensolver and verify that every selected eigenvalue has magnitude below \(10^{-8}\). The zero threshold is set to be 0.2.
\paragraph{TPCC (tuned scale).} For the tuned version, we manually select the scale parameter to include all the persistent topological features. In the Ellipses datasets, there does not exist a scale that captures the four rings, so we choose the scale that captures the two smaller rings. The selected scales for TCBS are visualized in Figure \ref{fig:tpcc_alpha_tuned_scales}. For the Malaria dataset, PH is computed via Diffusion distance. In the corresponding barcode shown in Figure \ref{fig:tpcc_alpha_tuned_scales_mal}, there does not exist a scale that captures the two rings. So we choose a scale that captures the ring that was born earlier.

\paragraph{Classical clustering baselines.}
All classical baselines operate directly on the unscaled input coordinates.
$k$-means uses the ground-truth number of clusters \(k\), with k-means++
initialization, \(10\) initializations, a maximum of \(100\) iterations,
tolerance \(10^{-4}\), Lloyd updates, and a fixed random seed of \(0\).
Spectral clustering (SC) also uses the ground-truth \(k\), an RBF affinity
with \(\gamma=1\) (the same setting in TOPF), $k$-means label assignment, and \(10\) initializations.
We evaluate SC using seeds \(100,\ldots,119\) and report the mean ARI, while
omitting its standard deviation in the table.
Agglomerative clustering (AgC) uses Ward linkage, Euclidean distance, no
connectivity constraint, and the ground-truth \(k\).

For DBSCAN, we define \(s_5(X)\) as the median 5th-nearest-neighbor distance,
excluding each point itself, and set \(\epsilon=\eta s_5(X)\). We search
\[
\eta\in\{0.50,0.75,1.00,1.25,1.50,2.00,3.00,4.00,6.00,8.00\},\]
\[
\texttt{min\_samples}\in\{3,5,10,15\}.
\]
The remaining parameters are fixed to Euclidean distance,
\(\texttt{algorithm}=\texttt{auto}\), \(\texttt{leaf\_size}=30\),
\(p=2\), and \(\texttt{n\_jobs}=1\). The configuration maximizing the
ground-truth ARI is selected independently for each dataset. Ties are resolved
by choosing the smaller \(\eta\), followed by the smaller
\(\texttt{min\_samples}\). DBSCAN does not use \(k\), and noise points labeled
as \(-1\) are treated as an additional predicted cluster when computing ARI.

ToMATo uses a kNN graph, the logDTM density estimator, and the ground-truth
number of clusters. Its neighborhood size is selected from $\{3,4,5,6,8,10,12,16,20,24,32,48,64\}$ by maximizing the ground-truth ARI independently for each dataset. Ties are
resolved in favor of the smaller \(k\). Candidates that do not produce exactly
ground-truth
number of clusters are excluded.

OPTICS, MeanShift, and Affinity Propagation (AP) are applied directly to the input coordinates and do not receive the ground-truth number of clusters. Dataset-wise Oracle configurations are selected by maximizing ground-truth ARI. For OPTICS, we search
\(\texttt{min\_samples}\in\{3,5,10,15,20,30,50\}\) and
\(\xi\in\{0.03,0.05,0.10,0.20\}\), while fixing \(\texttt{cluster\_method=xi}\), the Minkowski metric with \(p=2\), and \(\texttt{max\_eps}=\infty\). The noise label \(-1\) is retained as an additional predicted label when computing ARI. Ties are resolved by preferring smaller \(\texttt{min\_samples}\), followed by smaller \(\xi\).
For MeanShift, we set \(h=\eta s_5\), where \(s_5\) is the median fifth-nearest-neighbor distance, and search
\(\eta\in\{0.5,0.75,1,1.25,1.5,2,3,4,6,8,12,16,24,32\}\). We use \(\texttt{bin\_seeding=True}\), \(\texttt{cluster\_all=True}\), and \(\texttt{max\_iter=300}\), with ties resolved in favor of smaller \(\eta\).
For AP, the similarity is \(s_{ij}=-\lVert x_i-x_j\rVert_2^2\), and the preference is the \(q\)-quantile of all off-diagonal similarities. We search
$q\in\{0,0.0005,0.001,0.002,0.005,0.01,0.02,0.05,0.1,0.2,0.\allowbreak5,0.8,0.95\}$ and \(\texttt{damping}\in\{0.7,0.9\}\), with \(\texttt{max\_iter=200}\) and \(\texttt{convergence\_iter=15}\). Nonconverged candidates are excluded during Oracle selection. Ties prefer smaller \(q\), followed by smaller damping. AP parameters are selected at \(\texttt{random\_state}=0\), frozen for each dataset, and subsequently evaluated over 20 test seeds; the main table reports the resulting mean ARI.

\paragraph{Geo.}
Following TOPF, Geo denotes the concatenation of the 12-dimensional
point geometric descriptor produced by \texttt{pgeof} \cite{pgeof2023} and the original
point coordinates. We use \texttt{pgeof==0.2.0} and
\texttt{compute\_features\_optimal} with
$k_{\min}=1$, $k_{\mathrm{step}}=1$, and
$k_{\min\_\mathrm{search}}=1$. We search
$k_{\max}\in\{10,20,30,40,50\}$ using the same candidate set for every
dataset. For two-dimensional point clouds, a zero third coordinate is
added only when computing the pgeof descriptor, while the original
two-dimensional coordinates are used in the concatenated representation.
The resulting feature matrix is not standardized. We apply spectral
clustering with the ground-truth number of clusters, an RBF affinity,
$\gamma=1$, \texttt{assign\_labels=kmeans}, and
\texttt{n\_init=10}. For each dataset, $k_{\max}$ is selected by the
highest mean ground-truth ARI, with ties resolved in
favor of the smaller $k_{\max}$. We report the mean ARI and omit its
standard deviation in the extended table.
\paragraph{ISOMAP+k-medoids.} We apply ISOMAP to the unstandardized point coordinates and set the embedding dimension to the ambient dimension of each dataset. We search
$n_{\mathrm{neighbors}}\in\{5,10,15,20,30,40,50\}$ and select the value that maximizes the mean ARI on each dataset, yielding a dataset-wise Oracle setting. k-medoids uses Euclidean distance, k-medoids++ initialization, a maximum of 300 iterations, and the ground-truth number of clusters.

\begin{figure}[h]
    \centering
\includegraphics[width=\linewidth]
    {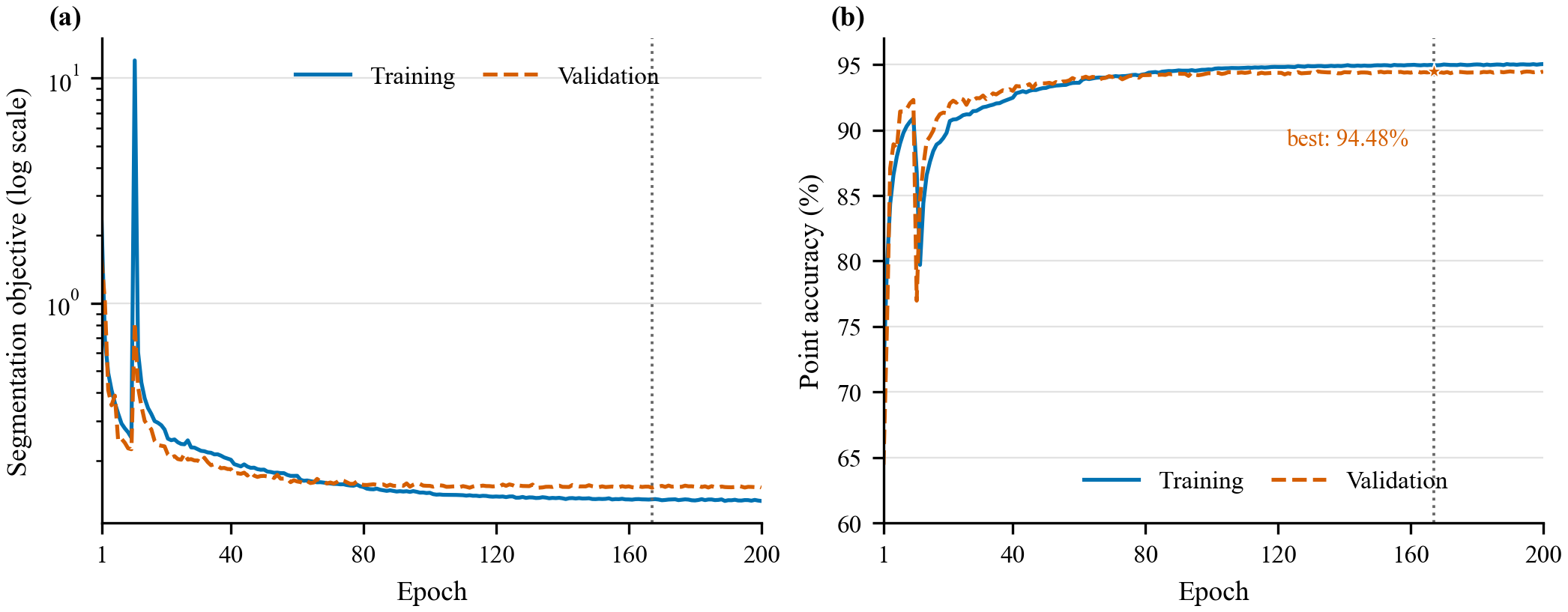}
    \caption{
    Training dynamics of the PointNet reproduction on ShapeNetPart.
    Panel (a) shows the training and validation segmentation objectives over
    200 epochs on a logarithmic scale, while panel (b) reports the corresponding
    point accuracies. The dotted vertical line denotes the selected checkpoint
    at epoch 167, which attains the highest validation point accuracy of
    94.483\%. The isolated increase in the training objective at epoch 11 is
    retained without smoothing or clipping. PointNet is trained once using
    training seed 0 on the fixed ShapeNetPart training/validation split; no
    cross-validation is performed.
    }
    \label{fig:pointnet-training-curves}
\end{figure}

\paragraph{PointNet} PointNet is a PyTorch reproduction trained for ShapeNetPart point
  segmentation on 12137 training and 1870 validation shapes, with 2048
  points per shape. Training uses Adam, batch size 32, 200 epochs, initial
  learning rate \(10^{-3}\), a factor-0.5 decay every 20 epochs clipped at
  \(10^{-5}\), zero weight decay, seed 0, and cross-entropy plus a
  \(10^{-3}\) feature-transform regularizer. No augmentation is used; the
  checkpoint with the highest validation point accuracy is retained. At inference, 2D clouds are zero-padded to 3D. Each full cloud is centered
  and divided by its maximum centered point radius. We extract the
  class-independent 128D point representation immediately after the learned
  feature transform. Within each cloud, every feature coordinate is z-scored and the resulting
  matrix is divided by \(\sqrt{128}\). This preserves all 128 dimensions and
  uses no PCA. Spectral clustering uses RBF affinity with \(\gamma=1\), Oracle
  \(k\), $k$-means label assignment with n\_init=10. TOPF does not release its PointNet code, checkpoint, extraction layer, feature
  normalization, or clustering configuration. The row is therefore labeled
  PointNet reproduction rather than an exact reproduction of TOPF's PN result. The training dynamics of the PointNet reproduction on ShapeNetPart is shown in Figure \ref{fig:pointnet-training-curves}.

\paragraph{WSD.}
We use the WSDesc model pretrained on 3DMatch in the official code provided in \cite{li2022wsdesc}.
All input points are used as keypoints, and two dimensional inputs are padded
with a zero third coordinate. The model produces 32 dimensional $L_2$
normalized descriptors, which are used without further standardization or PCA.
We search four coordinate scales,
$\{0.5X,X,2X,\text{unit sphere}\}$, and four LRF settings: identity, official
LRF with all available neighbors, official LRF with a 32 nearest neighbor
fallback, and PCA LRF with a 32 nearest neighbor fallback. The latter three use
$r\in\{0.15,0.30,0.60\}$, giving 40 candidates per dataset. Ground truth ARI at
seed 9 selects the adapter, with ties resolved lexicographically. The selected
descriptors are evaluated using a median-based RBF affinity and spectral
clustering with \texttt{assign\_labels=kmeans}, \texttt{n\_init}=10, and the
ground truth cluster number.

\paragraph{DGCNN.}
We use the DGCNN model pretrained for ShapeNetPart part segmentation provided in \cite{wang2019dynamic}. Each complete point cloud is centered and scaled to the unit sphere, while two
dimensional inputs are padded with a zero third coordinate. Raw point features
are used without standardization or PCA. We search
$k\in\{10,20,30,40\}$, all 16 ShapeNetPart object classes, and five layers:
\texttt{edge1\_64}, \texttt{edge2\_64}, \texttt{edge3\_64},
\texttt{edge\_concat\_192}, and \texttt{penultimate\_128}, giving 320 nominal
candidates per dataset. 
The selected features are evaluated using a median-based RBF affinity and
spectral clustering with \texttt{assign\_labels=kmeans},
\texttt{n\_init}=10, and the ground-truth cluster number. 

\paragraph{PCSR using Gaussian kernel.}
We evaluate PCSR with a Gaussian kernel on all seven TCBS datasets.
The representative-cycle pipeline uses the Alpha complex, with $H_1$
for two-dimensional datasets and $H_1$ and $H_2$ for three-dimensional
datasets. The Gaussian kernel for constructing point-to-cycle responses
is
\[
k_\sigma(x,y)
= \exp\!\left(-\frac{\lVert x-y\rVert_2^2}{2\sigma^2}\right).
\]
For each dataset, we set $\sigma=m\tilde d$, where $\tilde d$ is the
median Euclidean distance over distinct point pairs, and search
$m\in\{1/64,1/32,1/16,1/8,1/4,1/2,1,2,4\}$.
We select the multiplier that maximizes the mean spectral clustering
ARI across five tuning seeds and use that multiplier for both
clustering algorithms across 20 test seeds. The tuning and test runs
use the same point clouds with disjoint random seeds.

Both algorithms operate on the same PCSR response matrix, and the
number of clusters is set to the ground-truth class count.
$k$-means uses k-means++ initialization, 10 restarts, and at most 100
Lloyd iterations per restart. Spectral clustering constructs an RBF
affinity on the response vectors with $\gamma=1$ and assigns labels
by running $k$-means with 10 initializations in the spectral embedding.

\section{Supplementary Analysis}

\subsection{Physical and geometric Perspective of Gaussian PCSR}
To build an intuitive bridge between our ambient Gaussian kernel and classical topological formulations, it is insightful to examine the underlying mechanics of Gaussian PCSR from a continuous geometric perspective.

In algebraic topology, methods such as TOPF~\cite{grande2025pointlevel} construct discrete Hodge Laplacians on simplicial chain complexes to smooth and project persistent representative cycles onto harmonic subspaces. While mathematically rigorous, computing large-scale sparse Hodge Laplacian systems scales heavily with the size of the simplicial complex, strictly limiting their scalability. In contrast, Gaussian PCSR bypasses explicit combinatorial constructions by performing kernel-based aggregations directly in the ambient space with a highly scalable $\mathcal{O}(n|V_g|)$ complexity. 

The theoretical justification for this ambient relaxation becomes evident from a continuous function space perspective. In our formulation, the structural response operates on scalar functions defined on geometric vertices, which are mathematically formalized as \textit{0-forms}. The continuous Hodge Laplacian operating on 0-forms is exactly the familiar Laplace-Beltrami operator (the standard Laplacian) from classical calculus. The physical and intuitive meaning of this operator is profoundly straightforward: it is the fundamental operator governing \textit{heat diffusion} and \textit{image smoothing}.

\begin{figure}[h]
    \centering
\includegraphics[width=\linewidth]{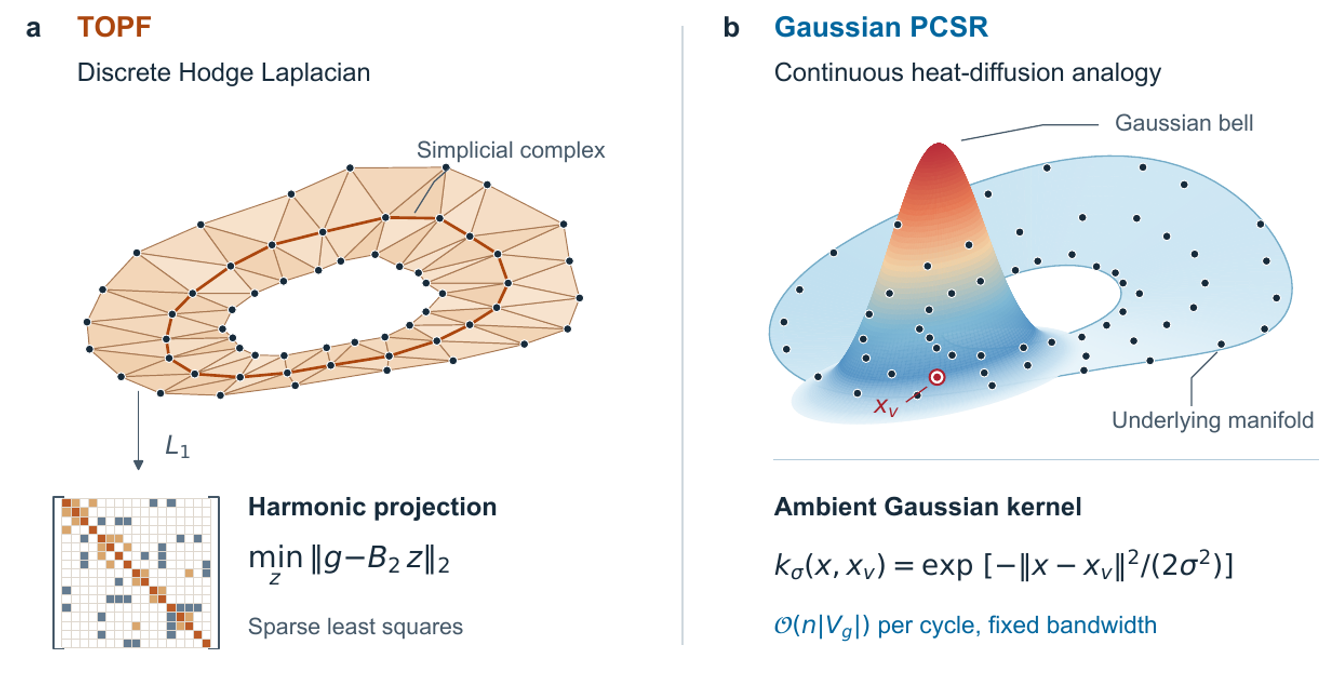}
    \caption{\textbf{Discrete and continuous smoothing on the same point cloud.}
\textbf{(a)} TOPF projects a representative cycle onto the harmonic subspace of the discrete Hodge Laplacian by sparse least squares.
\textbf{(b)} Gaussian PCSR averages ambient Gaussian kernels centered at cycle vertices, as illustrated by the heat-diffusion analogy.
For a given cycle with vertex set $V_g$, evaluating its response at $n$ points costs $\mathcal{O}(n|V_g|)$ at fixed bandwidth and ambient dimension.}
    \label{fig:pcsr-topf-compare}
\end{figure}

\textbf{Up to a normalization factor that depends on the bandwidth, the ambient Gaussian kernel is locally asymptotically equivalent to the intrinsic heat kernel on a smooth embedded manifold without boundary, in the limit of vanishing bandwidth and near the diagonal~\cite{belkin2003laplacian, coifman2006diffusion}.} As shown in Figure \ref{fig:pcsr-topf-compare}, PCSR naturally diffuses the localized topological signals across neighboring regions in the continuous limit. This allows Gaussian PCSR to intrinsically achieve the geometric smoothing benefits of Hodge Laplacian diffusion without the prohibitive computational overhead of algebraic structures.

\subsection{Stability to representative cycle} A natural theoretical question is whether PCSR is sensitive to the choice of representative cycles, as a homology class $[c_g] \in H_q(\mathcal{K}_\epsilon)$ defines an equivalence class up to boundaries ($\operatorname{im} \partial_{q+1}$). We show that our distributional formulation regularizes cycle perturbations in the input ambient space.

\begin{proposition}[Representative Cycle Stability]
\label{prop:stability}
Let $k: \mathbb{R}^d \times \mathbb{R}^d \to \mathbb{R}$ be a Gaussian RBF kernel with bandwidth $\sigma > 0$. Let $c_g, c_g' \in [c_g]$ be two homologous representative cycles for a persistent feature $g$, with corresponding vertex supports $V_g, V_{g'} \subset X$ and persistent distributions $\widehat{P}_g, \widehat{P}_{g'}$. For any point $x_i \in X$, the perturbation in its PCSR structural response is bounded by
\begin{equation}
\label{eq:stability_bound}
    \left| F(x_i, g) - F(x_i, g') \right| \le \frac{1}{\sigma} W_1(\widehat{P}_g, \widehat{P}_{g'}),
\end{equation}
where $W_1(\cdot, \cdot)$ denotes the 1-Wasserstein distance in $(\mathbb{R}^d, \|\cdot\|_2)$. Consequently, the global feature column deviation satisfies $\|F(\cdot, g) - F(\cdot, g')\|_\infty \le \delta / \sigma$ whenever $W_1(\widehat{P}_g, \widehat{P}_{g'}) \le \delta$.
\end{proposition}

For the Gaussian kernel, Proposition \ref{prop:stability} shows that representative changes produce small response perturbations whenever their support distributions are close in Wasserstein distance. Specifically, \(W_1(\widehat P_g,\widehat P_{g'})\leq\delta\) implies a maximum response deviation of at most \(\delta/\sigma\). Homological equivalence alone does not guarantee this condition. The kernel bandwidth $\sigma$ acts as a low-pass geometric filter. Empirical sensitivity to different reduction methods is evaluated separately in Section \ref{appendix: reduction}.



\begin{proof}
Let $\mathcal{H}$ be the RKHS associated with the normalized kernel $k$ and feature map $\phi: \mathbb{R}^d \to \mathcal{H}$, where $\|\phi(x)\|_{\mathcal{H}} = \sqrt{k(x, x)} = 1$ for all $x \in \mathbb{R}^d$. Let $\widehat{\mu}_g, \widehat{\mu}_{g'} \in \mathcal{H}$ denote the kernel mean embeddings of $\widehat{P}_g$ and $\widehat{P}_{g'}$.

For any point $x_i \in X$, the perturbation in its structural response is bounded via the Cauchy-Schwarz inequality:
\begin{align}
    \left| F(x_i, g) - F(x_i, g') \right| 
    &= \left| \left\langle \phi(x_i), \widehat{\mu}_g - \widehat{\mu}_{g'} \right\rangle_{\mathcal{H}} \right| \nonumber \\
    &\le \|\phi(x_i)\|_{\mathcal{H}} \|\widehat{\mu}_g - \widehat{\mu}_{g'}\|_{\mathcal{H}} \nonumber \\
    &= \|\widehat{\mu}_g - \widehat{\mu}_{g'}\|_{\mathcal{H}}. \label{eq:mmd_norm}
\end{align}
By Hilbert space duality, the RKHS distance $\|\widehat{\mu}_g - \widehat{\mu}_{g'}\|_{\mathcal{H}}$ equals the Maximum Mean Discrepancy (MMD) over the unit ball $\mathcal{B}_{\mathcal{H}} = \{h \in \mathcal{H} : \|h\|_{\mathcal{H}} \le 1\}$:
\begin{equation}
\label{eq:ipm_form}
    \|\widehat{\mu}_g - \widehat{\mu}_{g'}\|_{\mathcal{H}} 
    = \sup_{h \in \mathcal{B}_{\mathcal{H}}} \left| \mathbb{E}_{\widehat{P}_g}[h] - \mathbb{E}_{\widehat{P}_{g'}}[h] \right|,
\end{equation}
where $\mathbb{E}_{\widehat{P}}[h] = \int_{\mathbb{R}^d} h(x) \, d\widehat{P}(x)$. 

Next, we bound the Lipschitz constant of any $h \in \mathcal{B}_{\mathcal{H}}$. By the reproducing property, for any $x, y \in \mathbb{R}^d$:
\begin{align}
    |h(x) - h(y)| 
    &= \left| \langle h, \phi(x) - \phi(y) \rangle_{\mathcal{H}} \right| \nonumber \\
    &\le \|h\|_{\mathcal{H}} \|\phi(x) - \phi(y)\|_{\mathcal{H}} \nonumber \\
    &\le \|\phi(x) - \phi(y)\|_{\mathcal{H}}. \label{eq:h_lip}
\end{align}
For the Gaussian RBF kernel $k(x, y) = \exp(-\|x - y\|_2^2 / 2\sigma^2)$, applying $1 - e^{-u} \le u$ with $u = \|x - y\|_2^2 / (2\sigma^2) \ge 0$ gives
\begin{align}
    \|\phi(x) - \phi(y)\|_{\mathcal{H}}^2 
    &= k(x, x) + k(y, y) - 2k(x, y) \nonumber \\
    &= 2\left(1 - \exp\left(-\frac{\|x - y\|_2^2}{2\sigma^2}\right)\right) \nonumber \\
    &\le \frac{\|x - y\|_2^2}{\sigma^2}. \label{eq:phi_lip}
\end{align}
Taking the square root of Eq.~\eqref{eq:phi_lip} and combining it with Eq.~\eqref{eq:h_lip} yields
\begin{equation}
    |h(x) - h(y)| \le \frac{1}{\sigma} \|x - y\|_2,
\end{equation}
which implies that every $h \in \mathcal{B}_{\mathcal{H}}$ is $(1/\sigma)$-Lipschitz continuous, i.e., $\|h\|_{\mathrm{Lip}} \le 1/\sigma$.

Finally, by the Kantorovich-Rubinstein duality theorem, relaxing the supremum in Eq.~\eqref{eq:ipm_form} to all $(1/\sigma)$-Lipschitz functions gives
\begin{align}
    \|\widehat{\mu}_g - \widehat{\mu}_{g'}\|_{\mathcal{H}} 
    &\le \sup_{\|f\|_{\mathrm{Lip}} \le 1/\sigma} \left| \mathbb{E}_{\widehat{P}_g}[f] - \mathbb{E}_{\widehat{P}_{g'}}[f] \right| \nonumber \\
    &= \frac{1}{\sigma} \sup_{\|\tilde{f}\|_{\mathrm{Lip}} \le 1} \left| \mathbb{E}_{\widehat{P}_g}[\tilde{f}] - \mathbb{E}_{\widehat{P}_{g'}}[\tilde{f}] \right| \nonumber \\
    &= \frac{1}{\sigma} W_1(\widehat{P}_g, \widehat{P}_{g'}),
\end{align}
where $\tilde{f}=\sigma f$.
Substituting this into Eq.~\eqref{eq:mmd_norm} yields
\begin{equation}
    \left| F(x_i, g) - F(x_i, g') \right| \le \frac{1}{\sigma} W_1(\widehat{P}_g, \widehat{P}_{g'}).
\end{equation}
Taking the maximum over all $x_i \in X$ immediately gives $\|F(\cdot, g) - F(\cdot, g')\|_\infty \le \delta / \sigma$ whenever $W_1(\widehat{P}_g, \widehat{P}_{g'}) \le \delta$.
\end{proof}

\section{Supplementary Experiments}
\subsection{NMI results on TCBS}

\begin{table*}[t]
\centering
\caption{Quantitative performance comparison of clustering with PCSR and other features/clustering algorithms. PCSR, TOPF and TPCC use alpha complex, given the low ambient dimensionality of TCBS. We ran each
algorithm 20 times and list the mean Normalized Mutual Information (NMI) with standard deviation. Most stds caused by the initialization of SC and $k$-means are less than $0.001$. So here we do not report stds unless the feature construction has randomness factor, such as PCSR (random isolation partitions in kernel) and TPCC (random initialization of intermediate subspace clustering method).}
\label{tab:exp6_combined_nmi}
\resizebox{\textwidth}{!}{%
\begin{tabular}{lccccccccc}
\toprule
\multirow{2}{*}{Dataset} & \multicolumn{2}{c}{PCSR (Ours)} & \multicolumn{2}{c}{TOPF} & \multicolumn{2}{c}{TPCC (default scale)} & \multicolumn{2}{c}{TPCC (tuned scale)} & \multirow{2}{*}{ToMATo} \\
\cmidrule(lr){2-3} \cmidrule(lr){4-5} \cmidrule(lr){6-7} \cmidrule(lr){8-9}
& $k$-means & SC & $k$-means & SC & $k$-means & SC & $k$-means & SC & \\
\midrule
4Spheres & $\mathbf{0.963_{\pm 0.007}}$ & $0.960_{\pm 0.006}$ & $0.836$ & $0.837$ & $0.855_{\pm 0.060}$ & $0.811_{\pm 0.104}$ & $0.739_{\pm 0.015}$ & $0.706_{\pm 0.055}$ & $0.578$ \\
Ellipses & $0.815_{\pm 0.006}$ & $0.834_{\pm 0.022}$ & $\mathbf{0.957}$ & $\mathbf{0.957}$ & $0.371_{\pm 0.057}$ & $0.181_{\pm 0.086}$ & $0.628_{\pm 0.000}$ & $0.626_{\pm 0.000}$ & $0.658$ \\
4Circle+Grid & $0.840_{\pm 0.013}$ & $0.843_{\pm 0.009}$ & $0.834$ & $0.807$ & $0.351_{\pm 0.061}$ & $0.185_{\pm 0.076}$ & $0.781_{\pm 0.089}$ & $0.718_{\pm 0.169}$ & $0.867$ \\
HalvedCircle & $\mathbf{0.865_{\pm 0.019}}$ & $0.849_{\pm 0.024}$ & $0.701$ & $0.668$ & $0.449_{\pm 0.068}$ & $0.145_{\pm 0.084}$ & $0.808_{\pm 0.018}$ & $0.757_{\pm 0.019}$ & $0.261$ \\
2Spheres2Circles & $0.884_{\pm 0.005}$ & $\mathbf{0.899_{\pm 0.005}}$ & $0.898$ & $0.894$ & $0.615_{\pm 0.002}$ & $0.269_{\pm 0.002}$ & $0.737_{\pm 0.042}$ & $0.723_{\pm 0.166}$ & $0.818$ \\
SphereInCircle & $0.964_{\pm 0.011}$ & $\mathbf{0.975_{\pm 0.007}}$ & $0.944$ & $0.930$ & $0.796_{\pm 0.006}$ & $0.063_{\pm 0.000}$ & $0.785_{\pm 0.000}$ & $0.800_{\pm 0.000}$ & $0.703$ \\
Spaceship & $0.779_{\pm 0.023}$ & $0.802_{\pm 0.022}$ & $\mathbf{0.918}$ & $0.911$ & $0.558_{\pm 0.055}$ & $0.165_{\pm 0.118}$ & $0.737_{\pm 0.011}$ & $0.721_{\pm 0.075}$ & $0.586$ \\
\midrule
Mean & $0.873$ & $\mathbf{0.880}$ & $0.870$ & $0.858$ & $0.571$ & $0.260$ & $0.745$ & $0.722$ & $0.639$ \\
\bottomrule
\end{tabular}%
}

\resizebox{\textwidth}{!}{%
\begin{tabular}{lcccccccccccc}
Dataset & $k$-means & SC & DBSCAN & AgC & OPTICS & MeanShift & AP & Geo & Isomap & PointNet & WSDesc & DGCNN \\
\midrule
4Spheres & $0.574$ & $0.545$ & $0.425$ & $0.636$ & $0.422$ & $0.595$ & $0.545$ & $0.545$ & $0.577$ & $0.581$ & $0.355$ & $0.695$ \\
Ellipses & $0.655$ & $0.493$ & $0.815$ & $0.655$ & $0.720$ & $0.698$ & $0.719$ & $0.466$ & $0.665$ & $0.549$ & $0.564$ & $0.721$ \\
4Circle+Grid & $0.891$ & $0.898$ & $\mathbf{0.952}$ & $0.887$ & $0.917$ & $0.913$ & $0.897$ & $0.898$ & $0.847$ & $0.850$ & $0.607$ & $0.929$ \\
HalvedCircle & $0.280$ & $0.291$ & $0.359$ & $0.272$ & $0.395$ & $0.442$ & $0.442$ & $0.291$ & $0.301$ & $0.313$ & $0.369$ & $0.352$ \\
2Spheres2Circles & $0.614$ & $0.710$ & $0.840$ & $0.623$ & $0.804$ & $0.788$ & $0.421$ & $0.710$ & $0.608$ & $0.614$ & $0.336$ & $0.703$ \\
SphereInCircle & $0.083$ & $0.443$ & $0.867$ & $0.368$ & $0.756$ & $0.614$ & $0.489$ & $0.443$ & $0.518$ & $0.285$ & $0.965$ & $0.735$ \\
Spaceship & $0.609$ & $0.536$ & $0.720$ & $0.666$ & $0.643$ & $0.577$ & $0.686$ & $0.536$ & $0.593$ & $0.416$ & $0.514$ & $0.657$ \\
\midrule
Mean & $0.529$ & $0.559$ & $0.711$ & $0.587$ & $0.665$ & $0.661$ & $0.600$ & $0.556$ & $0.587$ & $0.515$ & $0.530$ & $0.684$ \\
\bottomrule
\end{tabular}
}
\end{table*}

The NMI results of different methods on the TCBS are provided in Table \ref{tab:exp6_combined_nmi}. The results are consistent with the ARI result in the main paper. PCSR with SC produce the best outcome, which is comparable with that of TOPF, followed by TPCC. Topological representations (PCSR, TOPF, TPCC) outperform ToMATo, non-topological baselines and deep representations.

\subsection{Visualization of different methods on TCBS}

The clustering outcome of different representation methods corresponding to Table \ref{tab:exp6_combined_nmi} are demonstrated in Figure \ref{fig:clustering-vis} and \ref{fig:clustering-vis-2}. ToMATo can not cluster well because it only considers 0-dimensional PH. 

\subsection{Effect of different reduction methods in PCSR}
\label{appendix: reduction}
Tables~\ref{tab:tcbs-reduction-kmeans-ari} and~\ref{tab:tcbs-reduction-kmeans-nmi}
show that six of the ten alternative reductions match the default Involuted
reduction on all seven TCBS datasets for both metrics. Chunk and Mixed remain
close to the default on average, while Exhaustive and Retrospective lower
macro-average ARI from 0.879 to 0.871 and NMI from 0.873 to 0.860. These two
methods improve both metrics on 4Circle+Grid and Spaceship, but yield their
largest declines on HalvedCircle. Thus, even with the same selected persistence
intervals, the choice of representative cycles can affect clustering performance
on individual datasets.

Figure~\ref{fig:tcbs-reduction-representatives} compares representatives of the
same selected persistence intervals. Exhaustive (R3) and Retrospective (R9)
produce identical chains across TCBS and change the vertex support of 24 of the
26 selected intervals relative to Involuted (R0). These changes have
dataset-dependent effects. Both $k$-means ARI and NMI increase on 4Circle+Grid and
Spaceship, while both decrease on HalvedCircle
(Tables~\ref{tab:tcbs-reduction-kmeans-ari} and~\ref{tab:tcbs-reduction-kmeans-nmi}).
On SphereInCircle, R3 and R9 change the $H_2$ triangles while preserving their
vertex set, so the corresponding PCSR feature and both clustering scores are
identical to those of R0.

The selected persistence intervals specify which topological features PCSR
uses, while their representative vertex sets determine the input to the
point-to-distribution kernel. Reporting both helps explain why reductions
with identical selected intervals can yield different clustering results.

\subsection{Effect of distributional kernel choice}
As shown in Table~\ref{tab:pcsr_gaussian_tcbs}, spectral clustering
achieves a macro average ARI of $0.915$ and NMI of $0.907$, compared
with $0.784$ and $0.817$ for $k$-means. Spectral clustering yields a higher
ARI on five of the seven datasets, while $k$-means scores higher on
4Spheres and the two methods tie on SphereInCircle. The largest
difference occurs on 2Spheres2Circles, where spectral clustering reaches
an ARI of $0.989$ and $k$-means reaches $0.236$ on the same response
matrix. The selected bandwidth reaches the lower search bound on both
2Spheres2Circles and SphereInCircle.

With spectral clustering, the Gaussian kernel increases the mean ARI
across datasets from $0.890$ to $0.915$ and the mean NMI from $0.880$
to $0.907$. It improves ARI on five of the seven datasets, with the
largest gain on 4Circle+Grid ($0.824$ to $0.949$).

With $k$-means, the isolation kernel achieves higher mean ARI
($0.879$ versus $0.784$) and NMI ($0.873$ versus $0.817$).
The ARI difference is driven by 2Spheres2Circles, where the isolation
and Gaussian kernels score $0.933$ and $0.236$, respectively.
Across the other six datasets, the Gaussian kernel has a slightly
higher mean ARI ($0.875$ versus $0.870$).

Under the TCBS protocol, the Gaussian kernel performs better on
average with spectral clustering, whereas the isolation kernel
performs better on average with $k$-means.

\subsection{Robustness against noise and outlier}
\begin{figure}[h]
    \centering
    \includegraphics[width=\linewidth]{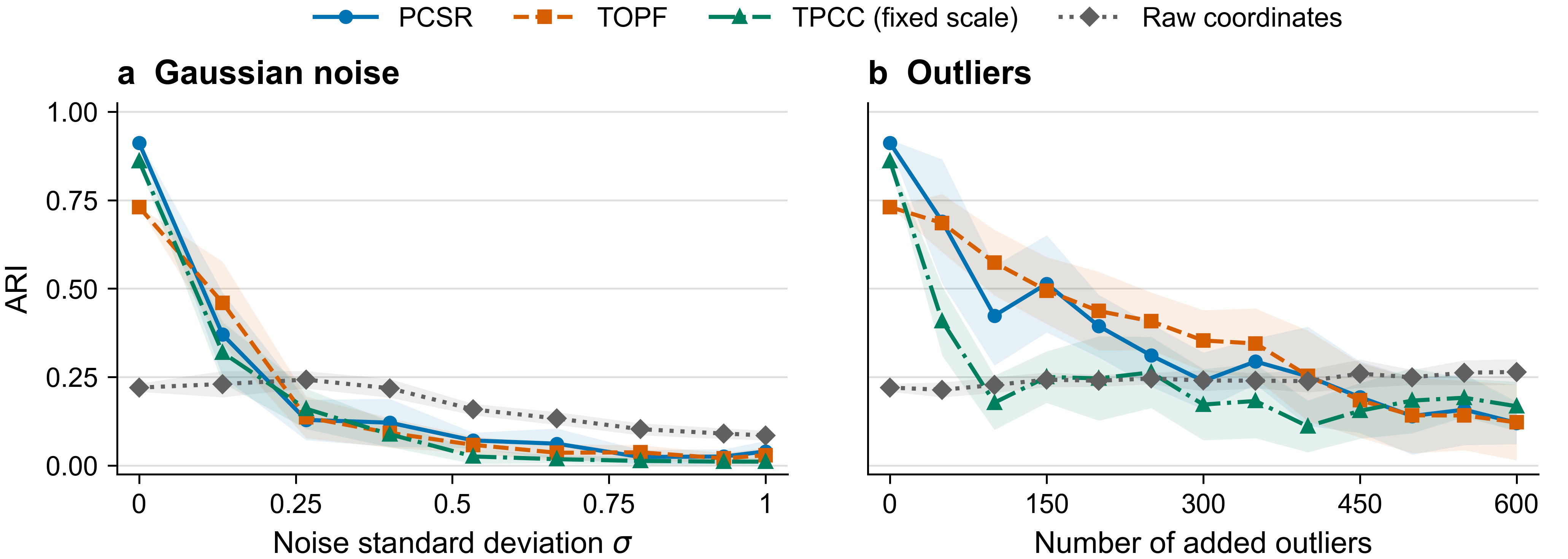}
    \caption{Robustness of $k$-means clustering on HalvedCircle under
    (a) Gaussian noise and (b) added outliers. Markers show mean adjusted
    Rand index (ARI) over ten runs per condition, and shaded bands show
    pointwise 95\% $t$ confidence intervals. ARI is evaluated on the
    original points.}
    \label{fig:halved-circle-robustness}
\end{figure}

We evaluate clustering robustness on HalvedCircle using the two perturbations
studied by Grande and Schaub~\cite{grande2025pointlevel}. We vary the standard
deviation of Gaussian noise and the number of added outliers separately.
Figure~\ref{fig:halved-circle-robustness} compares $k$-means on PCSR, TOPF,
and fixed-scale TPCC representations with $k$-means on the raw coordinates.

PCSR achieves a mean ARI of 0.912 on the clean point cloud. At the lowest
tested noise level ($\sigma=2/15$), its mean ARI drops to 0.370, while TOPF
achieves 0.460. At every tested noise level from $\sigma=4/15$ onward,
$k$-means on the raw coordinates achieves a higher mean ARI than clustering
on any of the three topological representations.

With 50 added outliers, PCSR and TOPF yield similar mean ARIs of 0.689 and
0.685, respectively, compared with 0.408 for TPCC. TOPF leads PCSR at most
tested counts between 100 and 400, and $k$-means on the raw coordinates leads
all methods at 450 or more outliers. On HalvedCircle, PCSR therefore performs
comparably to TOPF at the lowest tested outlier count, while even the lowest
tested Gaussian noise level substantially reduces its clustering accuracy.

In summary, compared with TOPF, PCSR has similar robustness against noise and outliers.

\subsection{Robustness under sampling}

\begin{figure}[h]
    \centering
\includegraphics[width=\linewidth]{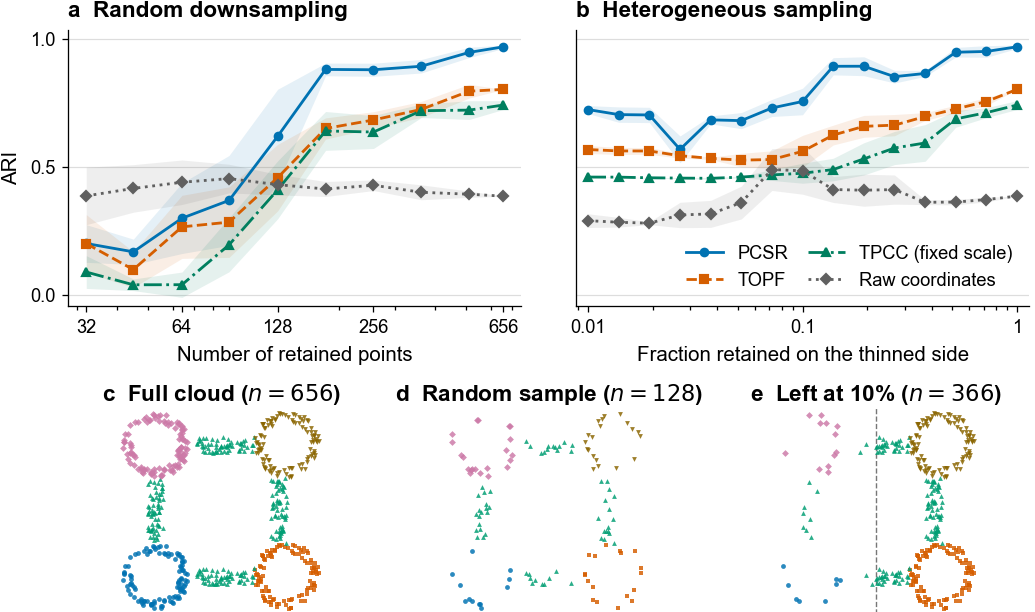}
    \caption{Clustering robustness on 4Spheres under (a) random downsampling and
    (b) heterogeneous sampling. Curves show mean ARI over ten runs, with
    pointwise 95\% $t$ confidence bands. Panels (c--e) show the full point cloud,
    a random sample of 128 points, and a sample retaining 10\% of the points
    on the left and all points on the right, respectively.}
    \label{fig:4spheres-sampling}
\end{figure}

We evaluate clustering under random downsampling and heterogeneous sampling on 4Spheres. Random downsampling draws points uniformly without replacement from the full cloud. Heterogeneous sampling retains all points on the right and randomly retains a fraction of the points on the left. We apply $k$-means to the representations from PCSR, TOPF, and TPCC, as well as to the raw coordinates. PCSR and TOPF are tuned separately at each sampling level, and TPCC uses the same selected scale throughout. Fig.~\ref{fig:4spheres-sampling} shows the mean ARI and pointwise 95\% confidence intervals over ten runs per condition.

Under random downsampling, PCSR achieves the highest mean ARI at every tested sample size of 128 points or more, reaching 0.880 with 181 of the original 656 points. At the tested sizes from 32 to 90 points, $k$-means on raw coordinates achieves the highest mean ARI. Under heterogeneous sampling, PCSR achieves the highest mean ARI at every tested retention fraction. When only 1\% of the points on the left are retained, PCSR achieves a mean ARI of 0.723, compared with 0.567 for TOPF and 0.460 for TPCC.

\textbf{This robustness of PCSR at low sampling densities can be attributed to PCSR's distributional formulation.} By modeling topological features via Kernel Mean Embeddings (KME), PCSR treats the input point cloud as empirical samples drawn from an underlying manifold. As long as the representative cycle outlines the overall geometric skeleton, the distributional kernel helps interpolate across local sampling voids. In contrast to Hodge Laplacian methods that require exact combinatorial connectivity, which is highly sensitive to severe subsampling, PCSR's distribution-centric design maintains stable topological affiliations even at reduced sampling rates.

\subsection{Failure cases of PCSR}

\begin{figure}[h]
    \centering
\includegraphics[width=\linewidth]{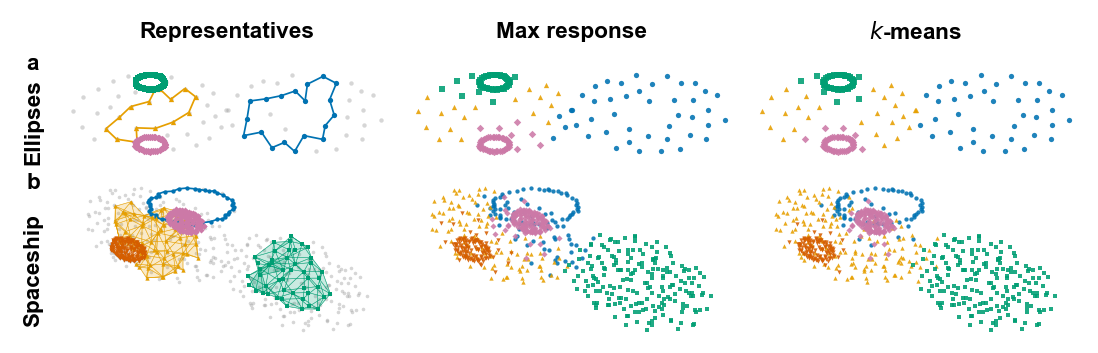}
    \caption{PCSR diagnostics on (a) Ellipses and (b) Spaceship for seed 100.
    From left to right, the panels show representative chains, assignments
    to the representative with the highest kernel response, and $k$-means
    clusters obtained from the full response vectors. Colored edges and
    translucent faces depict $H_1$ and $H_2$ chains. Cluster colors are
    matched to the maximum response groups by point overlap.}
    \label{fig:pcsr-failure-cases}
\end{figure}

While PCSR demonstrates strong performance across most benchmarks, it struggles on datasets featuring highly intertwined or densely entangled geometric structures, such as \textit{Ellipses} and \textit{Spaceship} (see Figure \ref{fig:pcsr-failure-cases}). \emph{These failure cases provide critical insights into the fundamental trade-off of our distributional relaxation approach.}

\paragraph{The Cost of Distributional Relaxation.}
The core innovation of PCSR and the source of its scalability is its bypass of the simplex space. By encoding a representative chain purely as an empirical spatial distribution of its supporting vertices, PCSR inherently discards the exact topological connectivity (i.e., the algebraic boundary relations) that a traditional Hodge Laplacian rigorously preserves. 

\paragraph{Mechanism of Failure.}
Our framework relies on a distributional kernel to infer topological affiliation. This implicitly assumes that topological membership correlates with spatial proximity and ambient density relative to the cycle's support. However, on datasets like \textit{Ellipses} and \textit{Spaceship}, individual topological structures are highly elongated and spatially cross each other. In these densely entangled regions, points belonging to distinct topological features lie extremely close in the ambient space. The kernel responses here become dominated by local spatial density rather than continuous geometric paths, causing ambient proximity to severely contradict actual topological membership.

\paragraph{Clustering Consequences.}
As a result, the response vectors in these intersecting regions blur the boundaries between distinct features. When standard algorithms like $k$-means are applied to this response matrix, they tend to erroneously fracture single, global topological features into localized, spatially compact clusters. \textbf{In summary, this highlights the primary limitation of PCSR: while replacing combinatorial simplex spaces with vertex-level empirical distributions unlocks unprecedented efficiency, it inevitably sacrifices the exact connectivity required to perfectly resolve severely intertwined adversarial geometries.}

\subsection{Ablation study on distributional kernel}

To evaluate the contribution of the distributional kernel (DK), we
compare two PCSR variants on TCBS using the same persistent topological features and corresponding 
representative cycles. Let $V_g$ be the set of distinct vertices in the
representative of topological feature $g$. With DK, PCSR computes each
point's similarity to the persistent distribution consisting of vertices in $V_g$.
Without DK, the feature records only vertex membership:
\[
F_{\mathrm{without\,DK}}(x_i,g)
= \frac{\mathbf{1}[x_i \in V_g]}{|V_g|},
\]
instead of $F(x_i,g)=K(\delta_{x_i},P_{V_g})$. Thus, each vertex in $V_g$ receives equal weight, and every point
outside $V_g$ receives zero in that feature. We apply the same $k$-means
settings to both feature matrices, set $k$ to the number of ground-truth
classes, and report mean ARI in Table \ref{tab:pcsr_support_ablation}.

\begin{table}[h]
\centering
\caption{Distributional kernel (DK) ablation on TCBS. Both PCSR variants
use the same representative cycles. We report mean ARI.}
\label{tab:pcsr_support_ablation}
\begin{tabular}{lccc}
\toprule
\multirow{2}{*}{Dataset} & \multicolumn{2}{c}{PCSR}
                        & \multirow{2}{*}{$\Delta\mathrm{ARI}$} \\
\cmidrule(lr){2-3}
                        & With DK & Without DK & \\
\midrule
4Spheres         & \textbf{0.965} & 0.152          & $+0.813$ \\
Ellipses         & \textbf{0.795} & 0.333          & $+0.461$ \\
4Circle+Grid     & \textbf{0.828} & 0.004          & $+0.824$ \\
HalvedCircle     & \textbf{0.916} & 0.153          & $+0.763$ \\
2Spheres2Circles & 0.933          & \textbf{0.997} & $-0.065$ \\
SphereInCircle   & 0.984          & \textbf{0.992} & $-0.008$ \\
Spaceship        & \textbf{0.735} & 0.275          & $+0.459$ \\
\midrule
Mean             & \textbf{0.879} & 0.415          & $+0.464$ \\
\bottomrule
\end{tabular}
\end{table}

Table~\ref{tab:pcsr_support_ablation} shows that the distributional kernel
improves $k$-means ARI on five of the seven TCBS datasets, raising the mean
ARI from 0.415 to 0.879. The support-only variant scores higher on
2Spheres2Circles and SphereInCircle, where vertex membership alone
already yields near-perfect clustering. Only 2Spheres2Circles and SphereinCircle are
unions of simple manifolds without noise and thus PCSR without DK
can recover meaningful features even without distributional kernel. The gains on the other datasets
show the benefit of using distributional kernel for building point representation.

\subsection{Time and memory costs under different hyperparameter settings in PCSR}
\label{appendix:para-time}

\begin{figure}[h]
    \centering
\includegraphics[width=\linewidth]{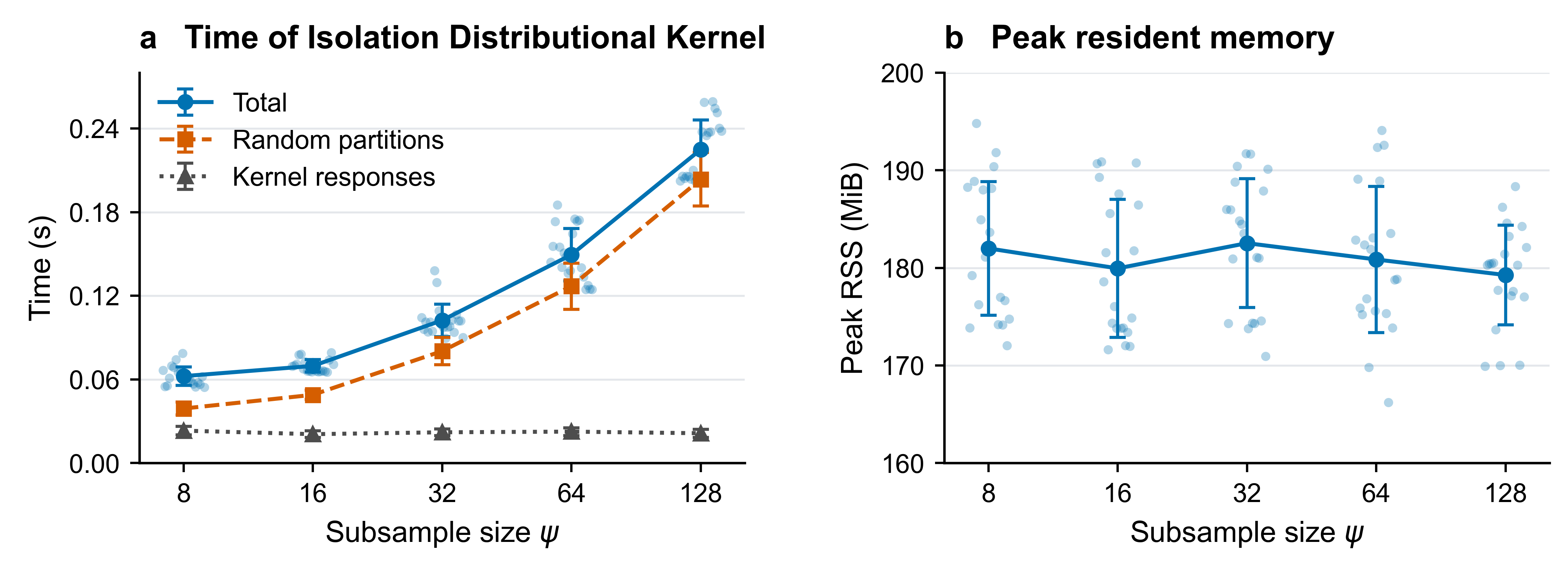}
    \caption{Time (a) and memory (b) costs of the post-PH stage in PCSR on the 2Spheres2Circles dataset. We consider different hyperparameter settings: different subsample size (or partition number) $\psi$ with fixed $t=200$ in Isolation Distributional Kernel (IDK).}
    \label{fig:PCSR_time_IDK}
\end{figure}

Here we consider the computational cost of PCSR under different hyperparameter settings. For the first PH-stage, the time cost is $1.515 \pm 0.046$\,s. For the second post-PH stage where the distributional kernel is applied, the time and memory costs under different hyperparameters are shown in Figure \ref{fig:PCSR_time_IDK}. The time cost grows with subspace size $\psi$ in IDK, up to around $0.24$\,s. Most of this time cost is attributed to building the feature map (via random partitions) for IDK. In contrast, the time cost for building the KMEs of persistent distributions and computing point-to-distribution similarities via inner products is negligible (around $0.02$\,s). The memory footprint remains stable under different $\psi$ choices and is drastically lower than that of the PH stage ($760.2 \pm 11.4$ MiB), primarily due to the sparse nature of the Isolation Distributional Kernel. Crucially, $\psi$ does not need to be excessively large in practice. As demonstrated by the sensitivity analysis in the main text (Figure 3c), a moderate $\psi=16$ or $32$ is sufficient to achieve stable and highly competitive clustering performance across benchmarks, providing a favorable trade-off between computational efficiency and accuracy.

\subsection{Scale-up on more datasets}
To further demonstrate the scalability of PCSR, we extend the scale-up evaluation presented in the main text. Following the strictly identical experimental settings and data scaling protocols as detailed in Section 6.2 of main paper, we conduct additional scale-up experiments on three more datasets: \textit{4Spheres}, \textit{HalvedCircle}, and \textit{SphereInCircle}.

\begin{figure}[h]
    \centering
    \includegraphics[width=\linewidth]{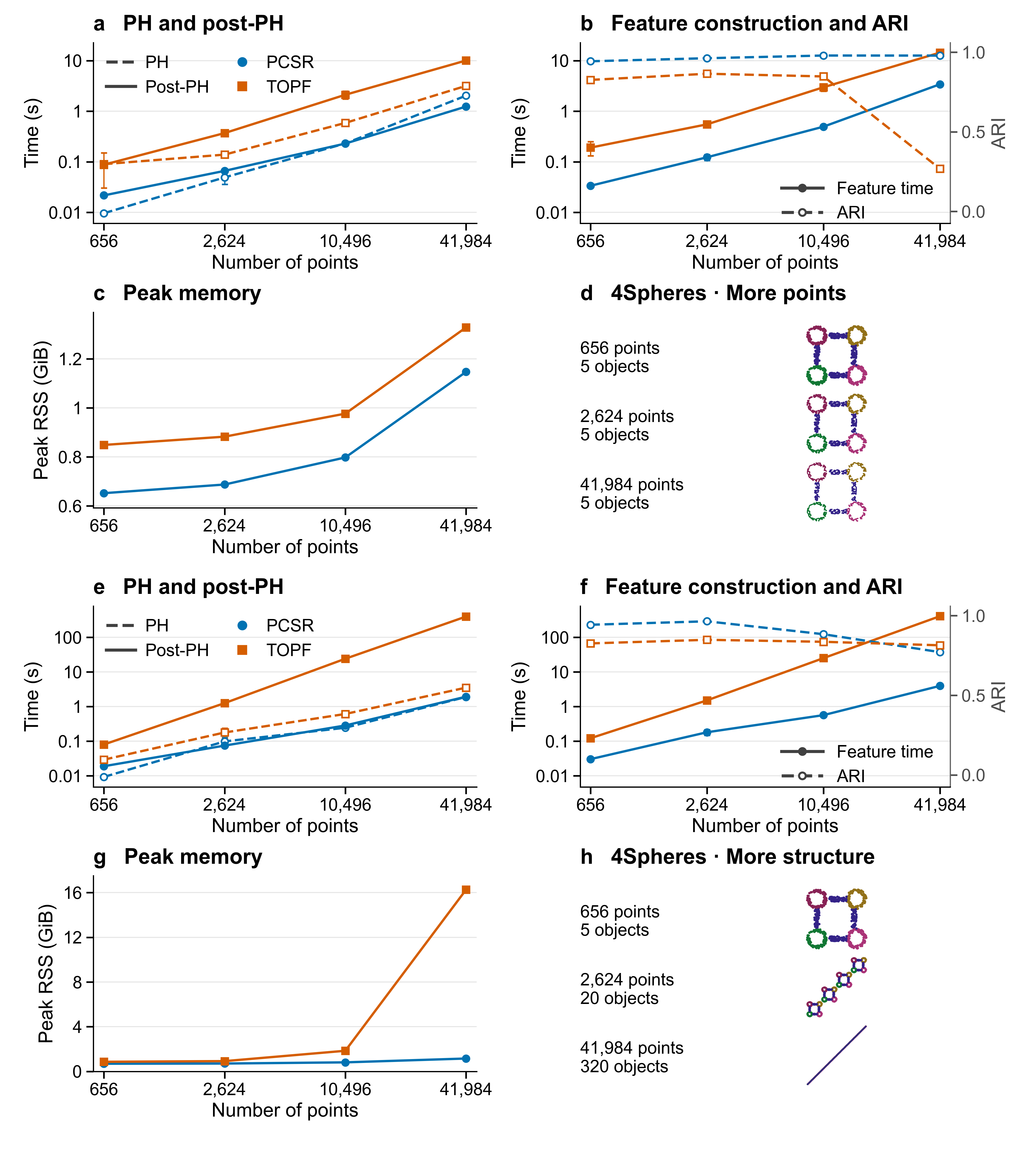}
    \caption{Scalability of PCSR and TOPF on 4Spheres under (a--d) increasing sampling density and (e--h) increasing structure count. The panels show PH and post-PH time, feature construction time and test ARI, peak RSS, and example point clouds.}
    \label{fig:scaleup-4spheres}
\end{figure}

\begin{figure}[h]
    \centering
    \includegraphics[width=\linewidth]{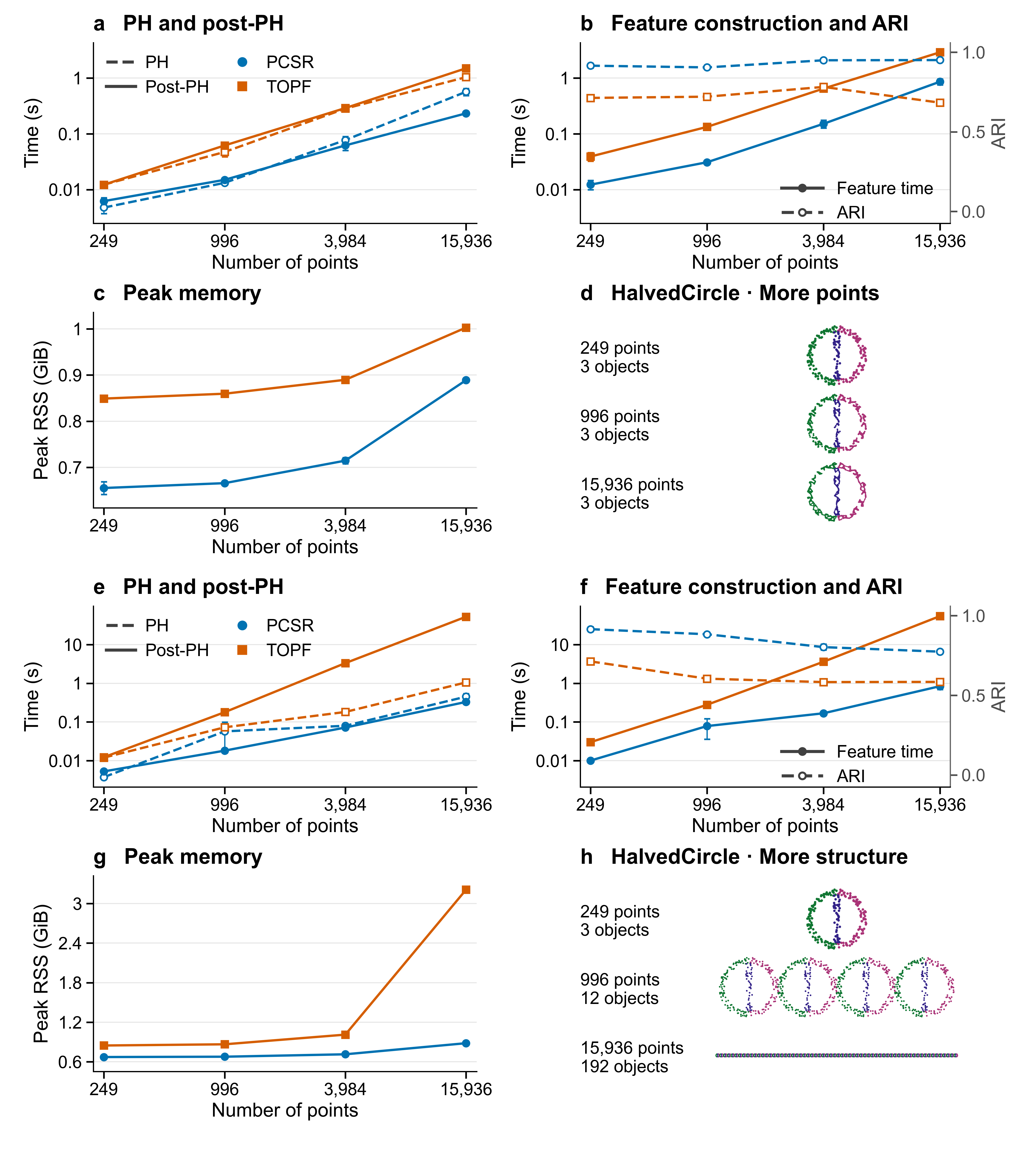}
    \caption{Scalability of PCSR and TOPF on HalvedCircle under (a--d) increasing sampling density and (e--h) increasing structure count. The panels show PH and post-PH time, feature construction time and test ARI, peak RSS, and example point clouds. }
    \label{fig:scaleup-halvedcircle}
\end{figure}

\begin{figure}[h]
    \centering
    \includegraphics[width=\linewidth]{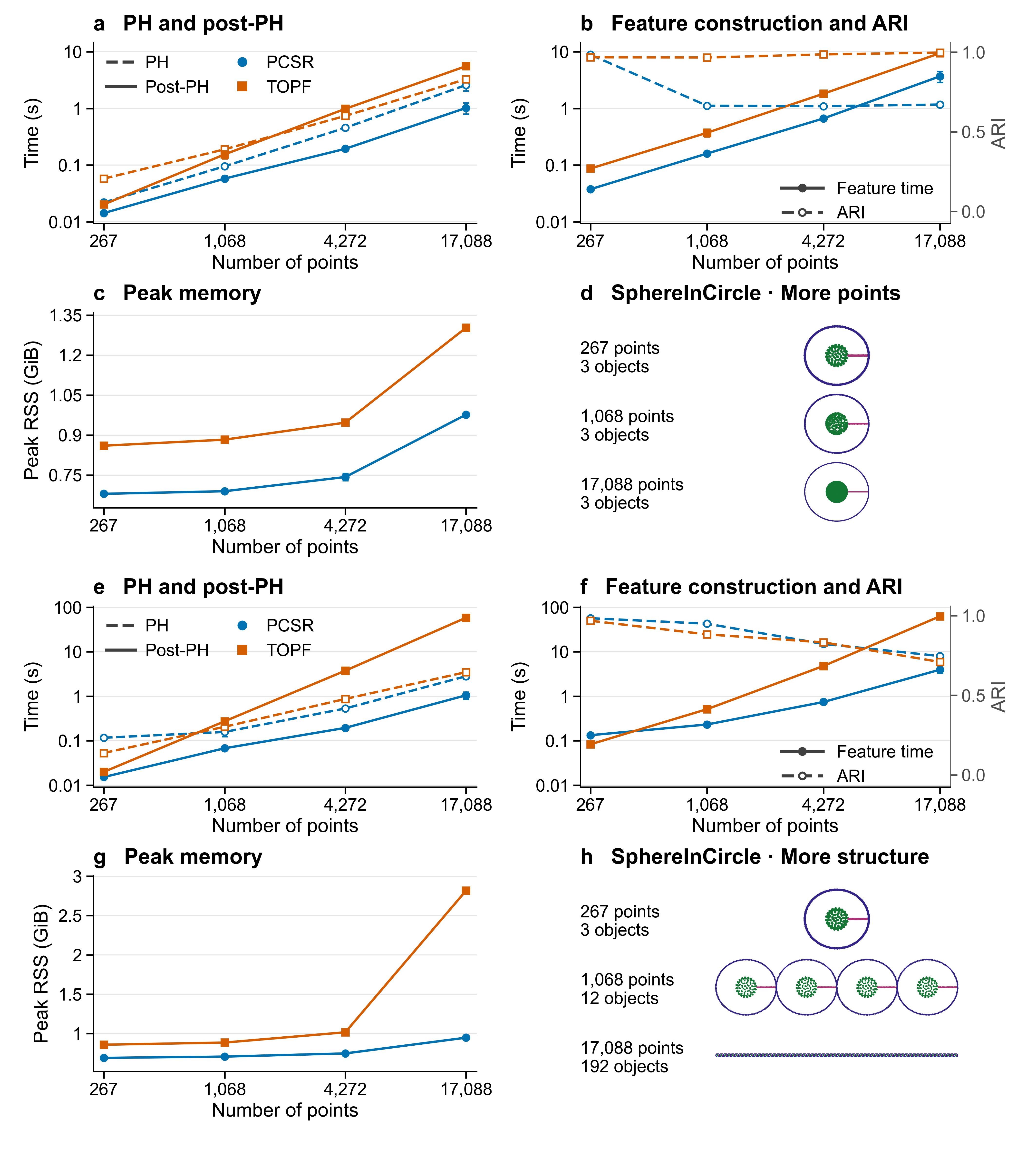}
    \caption{Scalability of PCSR and TOPF on SphereInCircle under (a--d) increasing sampling density and (e--h) increasing structure count. The panels show PH and post-PH time, feature construction time and test ARI, peak RSS, and example point clouds. }
    \label{fig:scaleup-sphereincircle}
\end{figure}

\begin{figure*}[t]
    \centering
    \includegraphics[width=\textwidth]{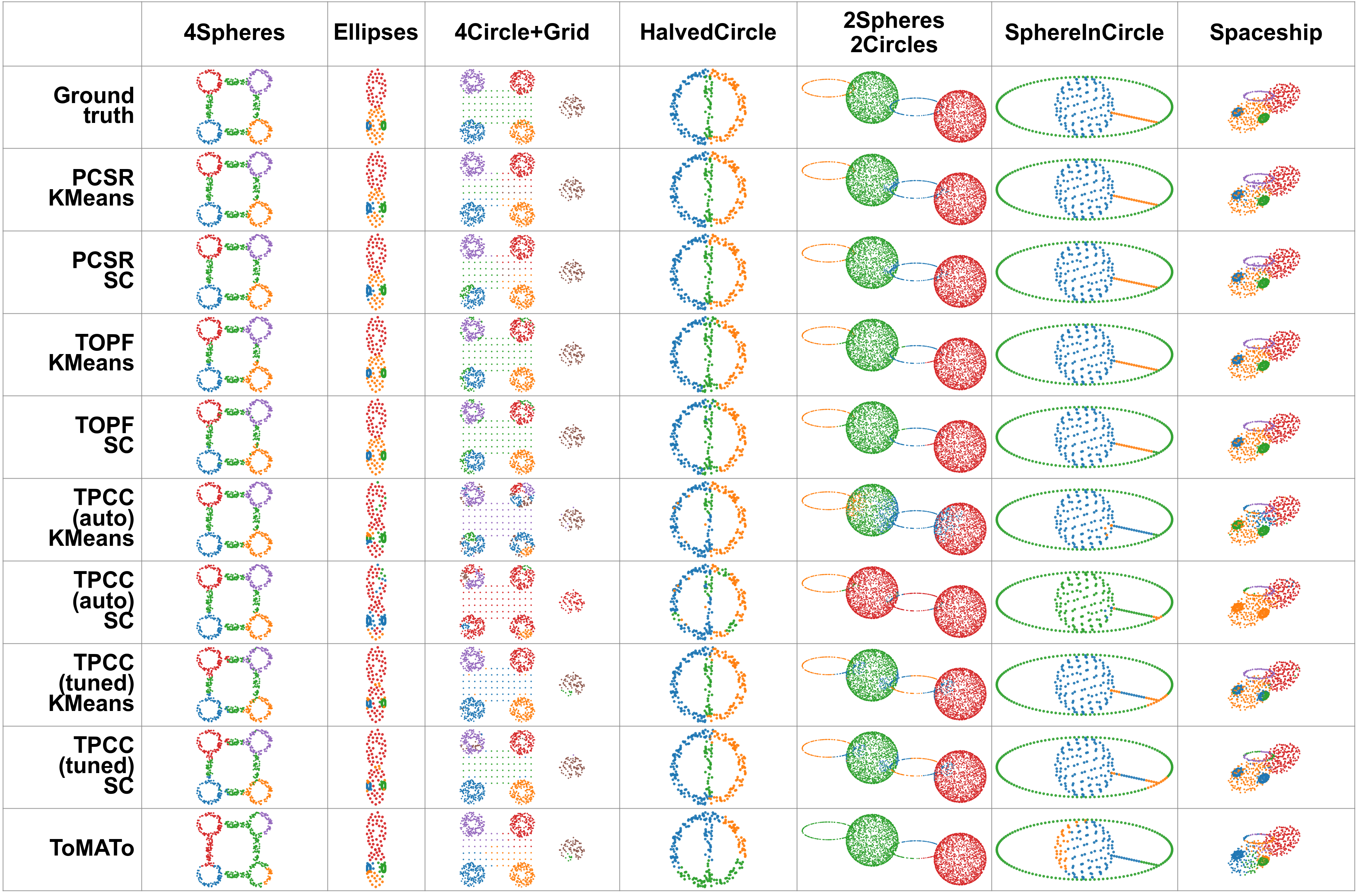}
    \caption{Visualization of clustering with topological point representations on TCBS.}
\label{fig:clustering-vis}
\end{figure*}

\begin{figure*}[t]
    \centering
    \includegraphics[width=\textwidth]{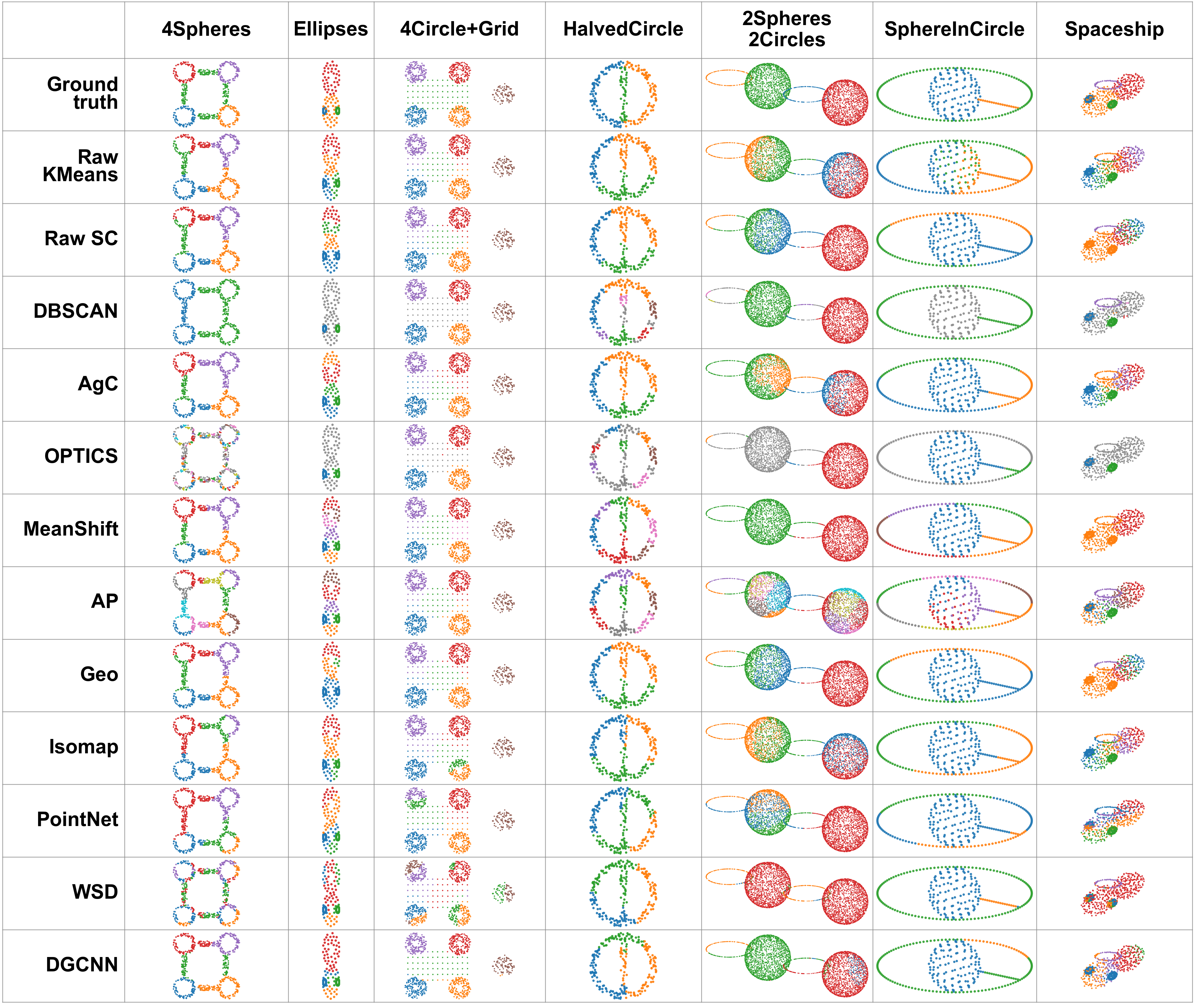}
    \caption{Visualization of clustering with non-topological point representations on TCBS.}
\label{fig:clustering-vis-2}
\end{figure*}

As illustrated in Figures \ref{fig:scaleup-4spheres}, \ref{fig:scaleup-halvedcircle}, and \ref{fig:scaleup-sphereincircle}, the empirical trends across all three additional datasets are consistent with our observations in the main text. Whether scaling the point sampling density (panels a--d) or the structural complexity (panels e--h), PCSR consistently demonstrates better computational scalability. Specifically, while TOPF suffers from severe bottlenecks in post-PH time and substantially higher peak memory (Peak RSS) as the data scales grow, PCSR maintains a lower post-PH time and memory footprint. Crucially, this extreme efficiency is achieved without sacrificing clustering quality, except for scaling with fixed structural complexity on \textit{SphereInCircle} dataset.

\begin{table*}[t]
\centering
\caption{Clustering performance of PCSR with a Gaussian kernel on TCBS.
Dataset rows report the mean and population standard deviation over 20 test runs.
The final row reports the unweighted mean across datasets.}
\label{tab:pcsr_gaussian_tcbs}
\small
\setlength{\tabcolsep}{4pt}
\begin{tabular}{lcccc}
\toprule
& \multicolumn{2}{c}{$k$-means} & \multicolumn{2}{c}{SC} \\
\cmidrule(lr){2-3} \cmidrule(lr){4-5}
Dataset & ARI & NMI & ARI & NMI \\
\midrule
4Spheres          & $0.952 \pm 0.000$ & $0.942 \pm 0.000$ & $0.921 \pm 0.000$ & $0.914 \pm 0.000$ \\
Ellipses          & $0.728 \pm 0.007$ & $0.758 \pm 0.004$ & $0.751 \pm 0.000$ & $0.777 \pm 0.000$ \\
4Circle+Grid      & $0.896 \pm 0.000$ & $0.892 \pm 0.000$ & $0.949 \pm 0.000$ & $0.938 \pm 0.000$ \\
HalvedCircle      & $0.948 \pm 0.002$ & $0.904 \pm 0.003$ & $0.959 \pm 0.000$ & $0.925 \pm 0.000$ \\
2Spheres2Circles  & $0.236 \pm 0.000$ & $0.468 \pm 0.000$ & $0.989 \pm 0.000$ & $0.968 \pm 0.000$ \\
SphereInCircle    & $0.992 \pm 0.000$ & $0.980 \pm 0.000$ & $0.992 \pm 0.000$ & $0.980 \pm 0.000$ \\
Spaceship         & $0.735 \pm 0.006$ & $0.776 \pm 0.003$ & $0.842 \pm 0.000$ & $0.847 \pm 0.000$ \\
\midrule
Mean              & $0.784$ & $0.817$ & $\mathbf{0.915}$ & $\mathbf{0.907}$ \\
\bottomrule
\end{tabular}
\end{table*}

\begin{table*}[t]
\centering
\setlength{\tabcolsep}{4pt}
\caption{$k$-means ARI for 11 persistence reduction methods on TCBS. Each dataset column reports the mean and population standard deviation over 20 runs. The final column reports the mean and population standard deviation of the seven-dataset macro-average computed separately for each paired seed. R0 is the default PCSR reduction.}
\label{tab:tcbs-reduction-kmeans-ari}
\resizebox{\textwidth}{!}{%
\begin{tabular}{lcccccccc}
\toprule
Reduction method & 4Spheres & Ellipses & 4Circle+Grid & HalvedCircle & 2Spheres2Circles & SphereInCircle & Spaceship & Macro mean \\
\midrule
R0 Involuted & $0.965_{\pm 0.008}$ & $0.795_{\pm 0.008}$ & $0.828_{\pm 0.022}$ & $0.916_{\pm 0.011}$ & $0.933_{\pm 0.004}$ & $0.984_{\pm 0.005}$ & $0.735_{\pm 0.040}$ & $0.879_{\pm 0.008}$ \\
R1 Direct homology & $0.965_{\pm 0.008}$ & $0.795_{\pm 0.008}$ & $0.828_{\pm 0.022}$ & $0.916_{\pm 0.011}$ & $0.933_{\pm 0.004}$ & $0.984_{\pm 0.005}$ & $0.735_{\pm 0.040}$ & $0.879_{\pm 0.008}$ \\
R2 Standard & $0.965_{\pm 0.008}$ & $0.795_{\pm 0.008}$ & $0.828_{\pm 0.022}$ & $0.916_{\pm 0.011}$ & $0.933_{\pm 0.004}$ & $0.984_{\pm 0.005}$ & $0.735_{\pm 0.040}$ & $0.879_{\pm 0.008}$ \\
R3 Exhaustive & $0.951_{\pm 0.004}$ & $0.754_{\pm 0.017}$ & $0.882_{\pm 0.021}$ & $0.819_{\pm 0.024}$ & $0.915_{\pm 0.003}$ & $0.984_{\pm 0.005}$ & $0.789_{\pm 0.010}$ & $0.871_{\pm 0.006}$ \\
R4 Row & $0.965_{\pm 0.008}$ & $0.795_{\pm 0.008}$ & $0.828_{\pm 0.022}$ & $0.916_{\pm 0.011}$ & $0.933_{\pm 0.004}$ & $0.984_{\pm 0.005}$ & $0.735_{\pm 0.040}$ & $0.879_{\pm 0.008}$ \\
R5 Twist & $0.965_{\pm 0.008}$ & $0.795_{\pm 0.008}$ & $0.828_{\pm 0.022}$ & $0.916_{\pm 0.011}$ & $0.933_{\pm 0.004}$ & $0.984_{\pm 0.005}$ & $0.735_{\pm 0.040}$ & $0.879_{\pm 0.008}$ \\
R6 Chunk & $0.965_{\pm 0.008}$ & $0.795_{\pm 0.008}$ & $0.828_{\pm 0.022}$ & $0.916_{\pm 0.011}$ & $0.915_{\pm 0.003}$ & $0.984_{\pm 0.005}$ & $0.736_{\pm 0.038}$ & $0.877_{\pm 0.007}$ \\
R7 Spectral sequence & $0.965_{\pm 0.008}$ & $0.795_{\pm 0.008}$ & $0.828_{\pm 0.022}$ & $0.916_{\pm 0.011}$ & $0.933_{\pm 0.004}$ & $0.984_{\pm 0.005}$ & $0.735_{\pm 0.040}$ & $0.879_{\pm 0.008}$ \\
R8 Swap & $0.965_{\pm 0.008}$ & $0.795_{\pm 0.008}$ & $0.828_{\pm 0.022}$ & $0.916_{\pm 0.011}$ & $0.933_{\pm 0.004}$ & $0.984_{\pm 0.005}$ & $0.735_{\pm 0.040}$ & $0.879_{\pm 0.008}$ \\
R9 Retrospective & $0.951_{\pm 0.004}$ & $0.754_{\pm 0.017}$ & $0.882_{\pm 0.021}$ & $0.819_{\pm 0.024}$ & $0.915_{\pm 0.003}$ & $0.984_{\pm 0.005}$ & $0.789_{\pm 0.010}$ & $0.871_{\pm 0.006}$ \\
R10 Mixed & $0.965_{\pm 0.008}$ & $0.795_{\pm 0.008}$ & $0.831_{\pm 0.025}$ & $0.916_{\pm 0.011}$ & $0.933_{\pm 0.004}$ & $0.984_{\pm 0.005}$ & $0.735_{\pm 0.040}$ & $0.880_{\pm 0.007}$ \\
\bottomrule
\end{tabular}%
}
\end{table*}

\begin{table*}[t]
\centering
\setlength{\tabcolsep}{4pt}
\caption{$k$-means NMI for 11 persistence reduction methods on TCBS. Each dataset column reports the mean and population standard deviation over 20 runs. The final column reports the mean and population standard deviation of the seven-dataset macro-average computed separately for each paired seed. R0 is the default PCSR reduction.}
\label{tab:tcbs-reduction-kmeans-nmi}
\resizebox{\textwidth}{!}{%
\begin{tabular}{lcccccccc}
\toprule
Reduction method & 4Spheres & Ellipses & 4Circle+Grid & HalvedCircle & 2Spheres2Circles & SphereInCircle & Spaceship & Macro mean \\
\midrule
R0 Involuted & $0.963_{\pm 0.007}$ & $0.815_{\pm 0.006}$ & $0.840_{\pm 0.013}$ & $0.865_{\pm 0.019}$ & $0.884_{\pm 0.005}$ & $0.964_{\pm 0.011}$ & $0.779_{\pm 0.023}$ & $0.873_{\pm 0.005}$ \\
R1 Direct homology & $0.963_{\pm 0.007}$ & $0.815_{\pm 0.006}$ & $0.840_{\pm 0.013}$ & $0.865_{\pm 0.019}$ & $0.884_{\pm 0.005}$ & $0.964_{\pm 0.011}$ & $0.779_{\pm 0.023}$ & $0.873_{\pm 0.005}$ \\
R2 Standard & $0.963_{\pm 0.007}$ & $0.815_{\pm 0.006}$ & $0.840_{\pm 0.013}$ & $0.865_{\pm 0.019}$ & $0.884_{\pm 0.005}$ & $0.964_{\pm 0.011}$ & $0.779_{\pm 0.023}$ & $0.873_{\pm 0.005}$ \\
R3 Exhaustive & $0.951_{\pm 0.004}$ & $0.775_{\pm 0.013}$ & $0.871_{\pm 0.013}$ & $0.792_{\pm 0.020}$ & $0.857_{\pm 0.003}$ & $0.964_{\pm 0.011}$ & $0.813_{\pm 0.008}$ & $0.860_{\pm 0.005}$ \\
R4 Row & $0.963_{\pm 0.007}$ & $0.815_{\pm 0.006}$ & $0.840_{\pm 0.013}$ & $0.865_{\pm 0.019}$ & $0.884_{\pm 0.005}$ & $0.964_{\pm 0.011}$ & $0.779_{\pm 0.023}$ & $0.873_{\pm 0.005}$ \\
R5 Twist & $0.963_{\pm 0.007}$ & $0.815_{\pm 0.006}$ & $0.840_{\pm 0.013}$ & $0.865_{\pm 0.019}$ & $0.884_{\pm 0.005}$ & $0.964_{\pm 0.011}$ & $0.779_{\pm 0.023}$ & $0.873_{\pm 0.005}$ \\
R6 Chunk & $0.963_{\pm 0.007}$ & $0.815_{\pm 0.006}$ & $0.840_{\pm 0.013}$ & $0.865_{\pm 0.019}$ & $0.857_{\pm 0.003}$ & $0.964_{\pm 0.011}$ & $0.780_{\pm 0.022}$ & $0.869_{\pm 0.005}$ \\
R7 Spectral sequence & $0.963_{\pm 0.007}$ & $0.815_{\pm 0.006}$ & $0.840_{\pm 0.013}$ & $0.865_{\pm 0.019}$ & $0.884_{\pm 0.005}$ & $0.964_{\pm 0.011}$ & $0.779_{\pm 0.023}$ & $0.873_{\pm 0.005}$ \\
R8 Swap & $0.963_{\pm 0.007}$ & $0.815_{\pm 0.006}$ & $0.840_{\pm 0.013}$ & $0.865_{\pm 0.019}$ & $0.884_{\pm 0.005}$ & $0.964_{\pm 0.011}$ & $0.779_{\pm 0.023}$ & $0.873_{\pm 0.005}$ \\
R9 Retrospective & $0.951_{\pm 0.004}$ & $0.775_{\pm 0.013}$ & $0.871_{\pm 0.013}$ & $0.792_{\pm 0.020}$ & $0.857_{\pm 0.003}$ & $0.964_{\pm 0.011}$ & $0.813_{\pm 0.008}$ & $0.860_{\pm 0.005}$ \\
R10 Mixed & $0.963_{\pm 0.007}$ & $0.815_{\pm 0.006}$ & $0.842_{\pm 0.015}$ & $0.865_{\pm 0.019}$ & $0.884_{\pm 0.005}$ & $0.964_{\pm 0.011}$ & $0.779_{\pm 0.023}$ & $0.873_{\pm 0.005}$ \\
\bottomrule
\end{tabular}%
}
\end{table*}

\begingroup
\graphicspath{%
  {figures/}%
  {figures/representative_cycles_grouped/}%
  {official_tcbs_main_table/results/pcsr_e2_reductions/figures/representative_cycles_grouped/}%
}
\newcommand{\TCBSRepresentativePage}[1]{%
  \includegraphics[page=#1,width=\textwidth,height=.84\textheight,keepaspectratio]{tcbs_representative_cycles.pdf}%
}
\begin{figure*}[p]
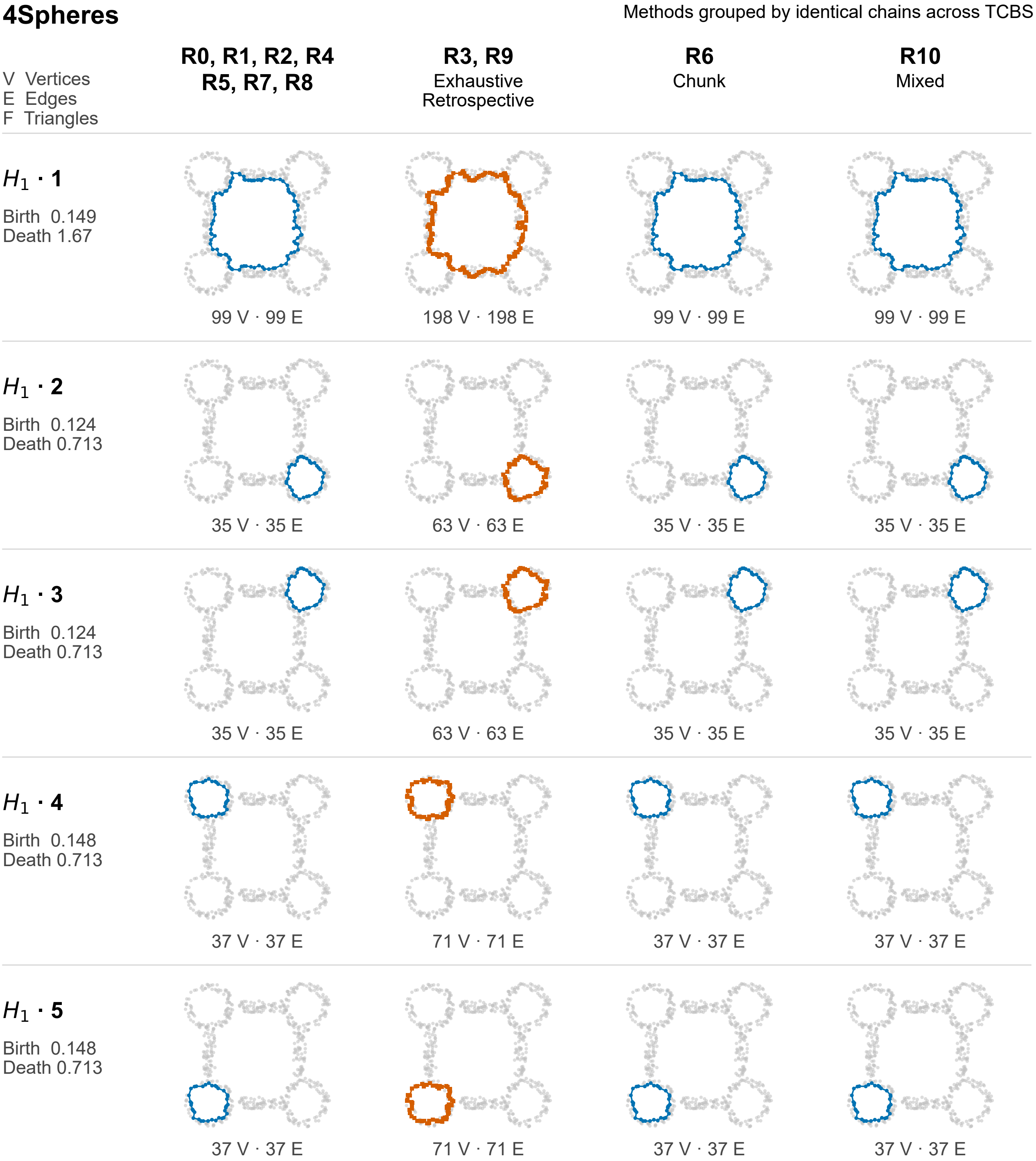

\centering
\TCBSRepresentativePage{1}
\caption{Representative cycles recovered by 11 persistence reduction methods
on seven TCBS datasets. Each page shows one dataset, and each row compares
representatives of the same selected persistence interval. Methods share a
column if their representative chains are identical for every selected
interval across all seven datasets. Gray points show the input cloud.
Colored edges show $H_1$ representatives, and colored triangles show $H_2$
representatives. V, E, and F denote vertex, edge, and triangle counts,
respectively.}
\label{fig:tcbs-reduction-representatives}
\end{figure*}

\newcommand{\TCBSRepresentativeContinuation}[1]{%
  \begin{figure*}[p]
  \centering
  \TCBSRepresentativePage{#1}
  \par\smallskip
  {\small\textbf{Figure~\ref{fig:tcbs-reduction-representatives} (continued).}}
  \end{figure*}%
}
\TCBSRepresentativeContinuation{2}
\TCBSRepresentativeContinuation{3}
\TCBSRepresentativeContinuation{4}
\TCBSRepresentativeContinuation{5}
\TCBSRepresentativeContinuation{6}
\TCBSRepresentativeContinuation{7}
\endgroup

\end{document}